\documentclass[10pt,letterpaper]{article}
\usepackage[T1]{fontenc}
\usepackage[utf8]{inputenc}
\usepackage[letterpaper,textwidth=6.48in,textheight=9.00in,top=1in,headheight=20pt,headsep=12pt,footskip=26pt]{geometry}
\usepackage{amsmath,amssymb}
\usepackage{newtxtext,newtxmath}
\usepackage[scaled=0.94]{sourcesanspro}
\usepackage{microtype}
\usepackage{graphicx,booktabs,multirow,makecell}
\usepackage{algorithm,algorithmic,enumitem}
\usepackage{placeins,caption,titlesec,fancyhdr,xcolor}
\usepackage{pgfplots}\pgfplotsset{compat=1.17} 
\usepackage[numbers,sort&compress]{natbib}
\usepackage{xurl}
\usepackage[unicode,bookmarksnumbered]{hyperref}
\usepackage{bookmark}
\bookmarksetup{open,openlevel=1}
\newcommand{\backsection}[1]{\section*{\phantomsection#1}\addcontentsline{toc}{section}{#1}}
\newcommand{\backsubsection}[1]{\subsection*{\phantomsection#1}\addcontentsline{toc}{subsection}{#1}}

\definecolor{ink}{HTML}{172A3C}
\definecolor{link}{HTML}{115B75}
\definecolor{softink}{HTML}{435866}
\definecolor{hairline}{HTML}{BACAD0}
\hypersetup{colorlinks=true,linkcolor=link,urlcolor=link,citecolor=link,
  pdftitle={Real-time structural response reconstruction via window cached attention and structured state-space layer},
  pdfauthor={Zian Deng, Xiangdong Liu, Xiaoyu Lang, Tingxiang Zhang, Haikuo Liu},
  pdfsubject={Mechanical Systems and Signal Processing 238 (2025) 113158},
  pdfkeywords={Response reconstruction, Real-time processing, Window cached attention, Structured state-space (S4) layer},
  pdfstartview=FitH}
\renewcommand{\headrule}{\hbox to\headwidth{\color{hairline}\leaders\hrule height .45pt\hfill}}
\titleformat{\section}{\color{ink}\sffamily\bfseries\fontsize{14}{16}\selectfont}{\thesection}{.65em}{}
\titleformat{\subsection}{\color{ink}\sffamily\bfseries\fontsize{12}{14}\selectfont}{\thesubsection}{.65em}{}
\titleformat{\subsubsection}{\color{ink}\sffamily\bfseries\fontsize{10.8}{13}\selectfont}{\thesubsubsection}{.65em}{}
\titlespacing*{\section}{0pt}{13pt plus 3pt minus 2pt}{5pt}
\titlespacing*{\subsection}{0pt}{10pt plus 2pt minus 2pt}{4pt}
\titlespacing*{\subsubsection}{0pt}{9pt plus 1pt minus 2pt}{3pt}
\setlist[enumerate]{label=(\arabic*),leftmargin=2em,topsep=4pt,itemsep=3pt,parsep=0pt}
\newcommand{\doi}[1]{\href{https://doi.org/#1}{\nolinkurl{doi:#1}}}
\newcommand{\pubdoi}{\href{https://doi.org/10.1016/j.ymssp.2025.113158}{doi.org/10.1016/j.ymssp.2025.113158}}
\newcommand{\paperlicense}{\href{https://creativecommons.org/licenses/by-nc-nd/4.0/}{CC BY-NC-ND 4.0}}
\fancypagestyle{firstpage}{%
  \fancyhf{}\renewcommand{\headrule}{}%
  \fancyfoot[L]{\sffamily\footnotesize\color{softink}%
    \textsuperscript{*}Corresponding author\enspace\href{mailto:xylang@bit.edu.cn}{xylang@bit.edu.cn} (X. Lang)\\
    \textcopyright\ 2025. This manuscript version is made available under the \paperlicense\ license.}%
  \fancyfoot[R]{\sffamily\small\color{softink}1}%
}

\begin{document}
\thispagestyle{firstpage}
\noindent{\sffamily\small\color{softink}%
  \textbf{Author manuscript}\enspace\textbar\enspace Mechanical Systems and Signal Processing \textbf{238} (2025) 113158\hfill\pubdoi}\par
\vspace{3pt}
\hrule height .7pt
\vspace{15pt}
{\raggedright\color{ink}\fontsize{19.5}{22.5}\selectfont\bfseries
  Real-time structural response reconstruction via\\
  window cached attention and structured state-space layer\par}
\vspace{10pt}
\noindent{\large Zian Deng,\quad Xiangdong Liu,\quad Xiaoyu Lang\textsuperscript{*},\quad Tingxiang Zhang,\quad Haikuo Liu}\par
\vspace{3pt}
\noindent{\small\itshape School of Automation, Beijing Institute of Technology, 5 South Zhongguancun Street, Beijing 100081, China}\par
\vspace{13pt}
\pdfbookmark[1]{Abstract}{abstract}
\noindent{\sffamily\bfseries\large\color{ink}Abstract}\par
\vspace{3pt}
\noindent
Deep learning methods have markedly advanced structural response reconstruction. However, most existing approaches rely on the sliding window strategy to process streaming measurements, introducing computational redundancy and latency that are incompatible with real-time requirements.
This study proposes WincaS4, a neural network that integrates a novel Window Cached Attention mechanism with the structured state-space (S4) model for real-time response reconstruction.
The Window Cached Attention maintains an incrementally updated key-value cache, enabling stepwise processing and reducing redundant computation over historical measurements.
Evaluation on simulated and experimental datasets shows that WincaS4 achieves superior reconstruction accuracy while reducing the average inference latency to 0.003\,s, thereby meeting real-time constraints under sampling rates up to 90\,Hz.
These results demonstrate the potential of WincaS4 as an effective solution for real-time structural health monitoring and other latency-sensitive applications.

\smallskip
\noindent{\small\textbf{Keywords}\enspace Response reconstruction, real-time processing, window cached attention, structured state-space (S4) layer\par}
\vspace{9pt}
{\color{hairline}\hrule height .5pt}

\section{Introduction}
Structural vibration measurement plays a vital role in various engineering applications, including structural health monitoring (SHM) \cite{zhang_optimal_2016, cao_reconstruction_2023}, damage diagnosis \cite{LI2012270,ZHANG201742}, and active control \cite{WANI2022103}. Sensors are typically deployed at critical locations to capture dynamic responses; however, certain regions may be inaccessible due to spatial constraints, harsh environments, sensor-induced mass loading, or cost limitations \cite{tan_computational_2020}.

To address these limitations, response reconstruction techniques aim to estimate responses at uninstrumented locations using measurements obtained from instrumented positions.  These methods can be broadly categorized into model-based and learning-based approaches.
Model-based methods rely on prior structural information from finite element analysis (FEA) or physical modeling. A commonly used technique is the transmissibility matrix, introduced by Ribeiro \cite{ribeiro_generalisation_2000}, which estimates responses at one coordinate set in the frequency domain based on known responses at another. Subsequent studies extended its use to structural response reconstruction and damage identification  \cite{law_structural_2011, li_structural_2015}. Another notable method is empirical mode decomposition (EMD) \cite{huang_empirical_1998}, first applied to response reconstruction by He et~al.~\cite{he_structural_2012}, followed by various improvements \cite{wan_structural_2014, yang_response_2023}.
In addition, Kalman-filter (KF) formulations constitute another important branch of model-based techniques.
By recursively combining prior model predictions with noisy sensor measurements, KF methods can estimate unknown structural states and external excitations even when only partial response data are available \cite{VETTORI2023109654, ZHU2023116573}.
However, model-based methods are susceptible to errors due to discrepancies between models and actual structures, including modeling inaccuracies, parameter uncertainties, and unmodeled dynamics.

In contrast, learning-based methods learn end-to-end mappings from data without relying on physical models. A typical approach involves convolutional neural networks (CNNs). Oh et~al.~\cite{oh_convolutional_2020} proposed a CNN for structural response reconstruction. Li et~al.~\cite{li_convolutional_2022} developed a CNN-based encoder--decoder for full-field reconstruction, trained on FEA-generated data. They later incorporated a physics-informed neural network \cite{li_finite_2024}, combining a convolutional autoencoder with an FEA-based model. Fan et~al.~\cite{fan_dynamic_2021} introduced a densely connected CNN framework, achieving strong noise robustness and high reconstruction accuracy.

Given the excellent sequence modeling capabilities of recurrent neural networks (RNNs), their application in structural response reconstruction has attracted considerable attention. Lu et~al.~\cite{lu_reconstruction_2023} proposed a bidirectional LSTM network capable of accurately reconstructing long-term acceleration responses even with sparse sensor deployment. Jiang et~al.~\cite{jiang_structural_2021} introduced an LSTM-based sequence-to-sequence framework enhanced with a soft attention mechanism, while Huang et~al.~\cite{huang_reconstruction_2024} developed a hybrid CNN--BiGRU model with squeeze-and-excitation modules, demonstrating robustness under varying environmental temperatures and improved reconstruction accuracy.

Beyond commonly used CNN and RNN architectures, alternative models have also been explored. Fan et~al.~\cite{fan_data_2021} proposed a segment-based conditional generative adversarial network for dynamic response reconstruction, outperforming DenseNet and traditional CNNs in both accuracy and noise robustness. They further enhanced this approach by integrating a self-attention mechanism into the generative adversarial network (GAN) \cite{fan_structural_2023}, achieving superior performance under extreme conditions. More recently, Shu et~al.~\cite{shu_df-cdm_2025} introduced a conditional diffusion model with data fusion, which demonstrated higher reconstruction accuracy and stability compared to conventional GAN-based methods.

While existing deep learning methods for structural response reconstruction have primarily focused on improving reconstruction accuracy \cite{lu_reconstruction_2023}, noise immunity \cite{fan_data_2021}, and physical interpretability \cite{li_finite_2024}, the real-time performance of learning-based methods has attracted little attention.
 Typically, these approaches assume fixed-length sequences or batch processing, often targeting scenarios without stringent time constraints.
With the advancement of structural health monitoring (SHM) and fault diagnosis towards online scenarios \cite{5988584, MISHRA2022103954}, there is a growing demand for real-time and online processing capabilities.
As the foundation for these upper-level applications, the latency of the response reconstruction stage should be strictly smaller than the sensor sampling interval, ensuring immediate reconstruction after each measurement arrives. Otherwise, delays introduced during response reconstruction would inevitably propagate upwards, adversely affecting the effectiveness and responsiveness of SHM and damage diagnosis frameworks \cite{HE2022104168}.

Currently, real-time structural response reconstruction is dominated by model-based techniques.
Representative examples include KF formulations, such as the joint input--state estimator (JIS)\cite{LOURENS2012310} and dual Kalman filter (DKF)\cite{MAES2016245}.
Petersen et~al.~\cite{petersen_estimation_2018} applied both JIS and DKF to a floating bridge, reporting throughputs of 36{,}000 samples/s and 3600~samples/s for JIS and DKF, respectively.
Another notable study by Oh et~al.~\cite{oh_real-time_2023} achieved real-time inverse force and response estimation via an implicit reduced-order model--based scheme, with a throughput of 2173~samples/s (0.46~ms per step).
By leveraging physical models and recursive, stepwise inference, many model-based methods readily meet stringent real-time performance requirements.
Nevertheless, their effectiveness is limited by model inaccuracies and unmodeled dynamics, precisely where learning-based methods have the potential to excel. Data-driven methods explicitly designed for real-time response reconstruction remain scarce in the response reconstruction literature.

Although simple RNNs enable recursive, real-time inference, their insufficient reconstruction accuracy limits their adoption in structural response reconstruction.
Existing learning-based methods in this domain primarily use techniques, such as bidirectional architectures, deep convolutional layers, and diffusion frameworks, to enhance reconstruction accuracy.
However, these techniques either inherently sacrifice or entirely lack recursive and causal inference capabilities, complicating their application to continuous, unbounded data streams in real-time scenarios.
To accommodate such online streaming data, current learning-based methods resort to sliding-window processing, which segments continuous data into fixed-length windows for incremental processing \cite{fan_dynamic_2021, kuok_model-free_2020}.
Although sliding-window methods offer a practical workaround, they inherently introduce increased latency and computational redundancy due to the requirement of waiting for an entire window to form and repeatedly processing overlapping segments of historical data.
These limitations significantly hinder their applicability in strictly latency-sensitive applications.

To address these limitations, we propose WincaS4, a neural network specifically designed for real-time response reconstruction. WincaS4 integrates a novel Window Cached Attention mechanism with a structured state-space (S4) layer. Specifically, the Window Cached Attention maintains and iteratively updates a key-value cache, enabling it to process streaming data incrementally in a recurrent-like manner. Similarly, the S4 layer inherently possesses recurrent computation capability.
As a result, the entire WincaS4 network can perform stepwise inference over streaming data, reconstructing responses immediately upon the arrival of each sensor measurement.
Additionally, historical computations are confined exclusively to the Window Cached Attention mechanism, freeing other network layers from redundant processing. Thus, WincaS4 achieves real-time inference capability with low latency and reduced computational redundancy.
A comparative evaluation against multiple baseline models shows that WincaS4 achieves higher reconstruction accuracy, especially under conditions with fewer sensors and complex structural dynamics. Its average inference latency is 0.003\,s---well below the real-time limits of 0.02\,s and 0.011\,s imposed by 50\,Hz and 90\,Hz sampling rates, respectively. These results suggest that WincaS4 holds great potential for real-time applications, particularly in latency-sensitive tasks such as damage diagnosis, as well as time-critical scenarios within SHM. It should be noted that the reported real-time inference performance depends on the specific hardware and software platform used in this study, and may vary under different computational environments.

The remainder of this paper is organized as follows. Section 2 formulates the response reconstruction problem for real-time scenarios and highlights the limitations of existing sliding-window approaches. Section 3 provides a comprehensive description of the proposed network, including its key components and underlying mechanisms. The model is validated on synthetic datasets in Section 4 and on experimental data collected via a motion capture system in Section 5. Finally, Section 6 concludes the paper.

\section{Problem formulation}
Structural response reconstruction serves as a foundational module for real-time SHM, which requires all processing stages to operate in real time \cite{kaya_real-time_2015}. Although subsequent analysis and diagnosis stages may have varying real-time requirements \cite{sakiyama_novel_2021, DEALMEIDACARDOSO2019109364}, the underlying response reconstruction stage imposes more stringent real-time constraints. Specifically, reconstructed responses must be generated immediately upon receiving each sensor measurement, as delays introduced at this stage propagate upwards, negatively affecting the responsiveness of subsequent processing stages and the overall SHM system performance. Consequently, the per-frame latency (defined as the time elapsed from receiving a frame of sensor measurements to obtaining its corresponding reconstructed response) must not exceed the sensor sampling interval \cite{niu_online_2015}.

\begin{figure}[!htbp]
	\centering
	\includegraphics[width=0.99\linewidth]{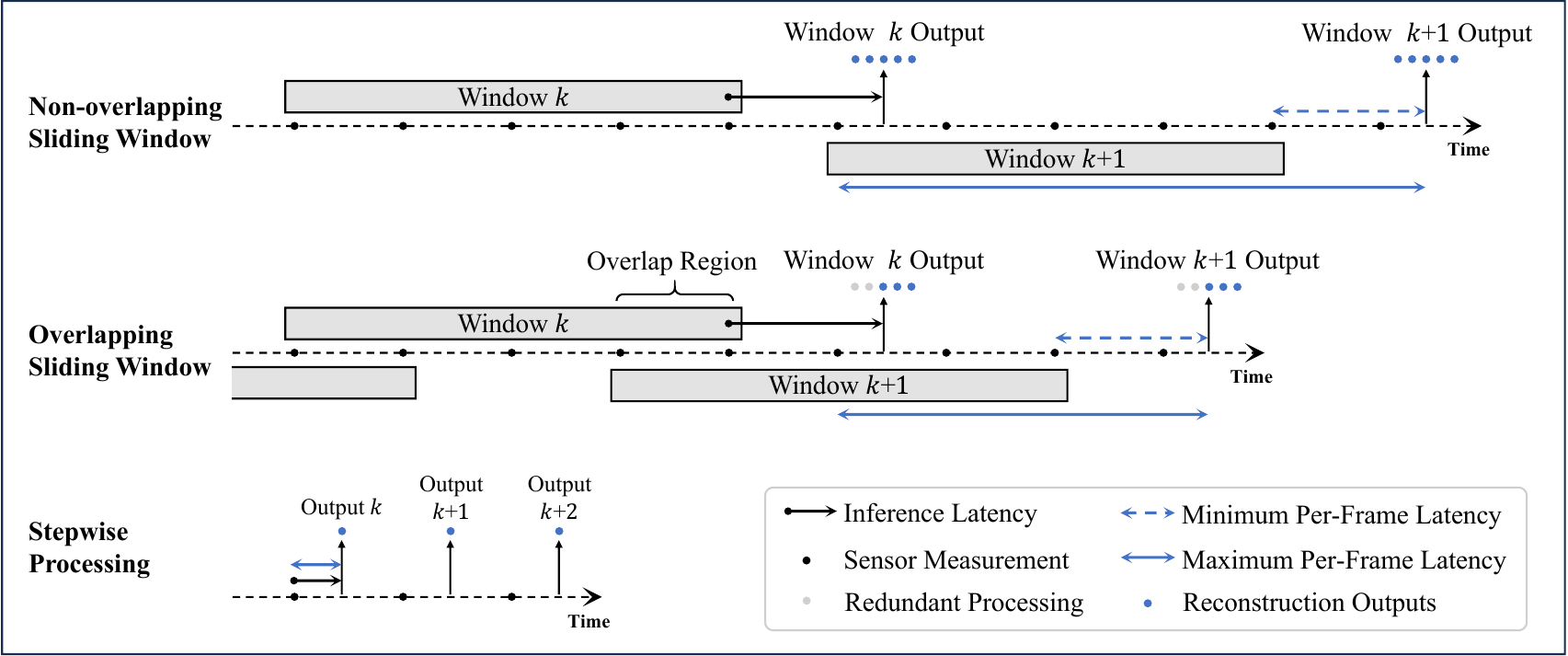}
	\caption{Schematic comparison of non-overlapping sliding windows, overlapping sliding windows, and stepwise processing. For stepwise processing, the per-frame latency equals the inference latency.}
	\label{fig:comparison}
\end{figure}

Learning-based methods predominantly adopt the sliding window approach to handle streaming data, yet this strategy often fails to satisfy the stringent real-time requirements of response reconstruction. Apart from the inference latency inherent to reconstruction networks, an additional latency arises from the time required to accumulate a complete fixed-length window. This latency significantly increases the average per-frame latency. Consequently, the effective sampling frequency perceived by downstream processing stages is reduced from the original sensor sampling frequency to the reconstruction output frequency, defined by the rate at which the reconstruction network outputs each new window of reconstructed responses.

Fig.~\ref{fig:comparison} compares the sliding window approach with stepwise processing, which processes each frame of sensor measurements immediately based solely on the current frame's input. The sliding window approach is illustrated in two scenarios: overlapping and non-overlapping windows. The overlapping sliding window approach employs a stride smaller than the window length, which increases the reconstruction output frequency and reduces average per-frame latency by shortening the maximum window-formation time. However, the temporal duration corresponding to the stride length must remain longer than the inference latency. Otherwise, sensor measurements accumulates faster than it can be processed. Additionally, overlapping sliding windows inherently introduce computational redundancy, raising the per-frame latency floor and thus hindering the real-time response reconstruction.

In summary, existing learning-based techniques seldom meet the above real-time constraints. Here, real-time response reconstruction refers to producing a reconstructed response for each measurement frame within the sensor sampling interval, thereby requiring that the inference latency of the reconstruction algorithm be strictly smaller than the sampling period. The core challenge is therefore to design a learning-based algorithm that (i) operates strictly in stepwise processing and (ii) preserves high reconstruction accuracy under the stringent requirement of real-time operation. These requirements motivate the development of WincaS4, which is presented in detail in the following section as the proposed solution to enable real-time response reconstruction.

\section{Methodology}
To enable real-time response reconstruction under strict latency constraints, WincaS4 is proposed as a learning-based solution tailored for streaming data. This section presents the overall architecture of WincaS4 and elaborates on its key components. The associated per-frame latency is also discussed, followed by a description of the training procedure and implementation details.

\subsection{WincaS4}
The notations and data structure used in the WincaS4 model are first defined. Let \(\boldsymbol{x}_k \in \mathbb{R}^{N_i \times 1}\) denote the measured responses (e.g., displacements) from \(N_i\) sensors at time step \(k\). Over \(L\) time steps, these measurements are represented as a matrix \(\boldsymbol{x}_{1:L} \in \mathbb{R}^{L \times N_i}\).
The unmeasured responses to be estimated at \(N_o\) target locations are denoted by \(\boldsymbol{y}_k \in \mathbb{R}^{N_o \times 1}\), with the full sequence represented as \(\boldsymbol{y}_{1:L} \in \mathbb{R}^{L \times N_o}\).
Additionally, $L_k$ denotes the current generated or processed sequence length during online inference, which increases with each step.

\begin{figure}[!htbp]
	\centering
	\includegraphics[width=0.92\linewidth]{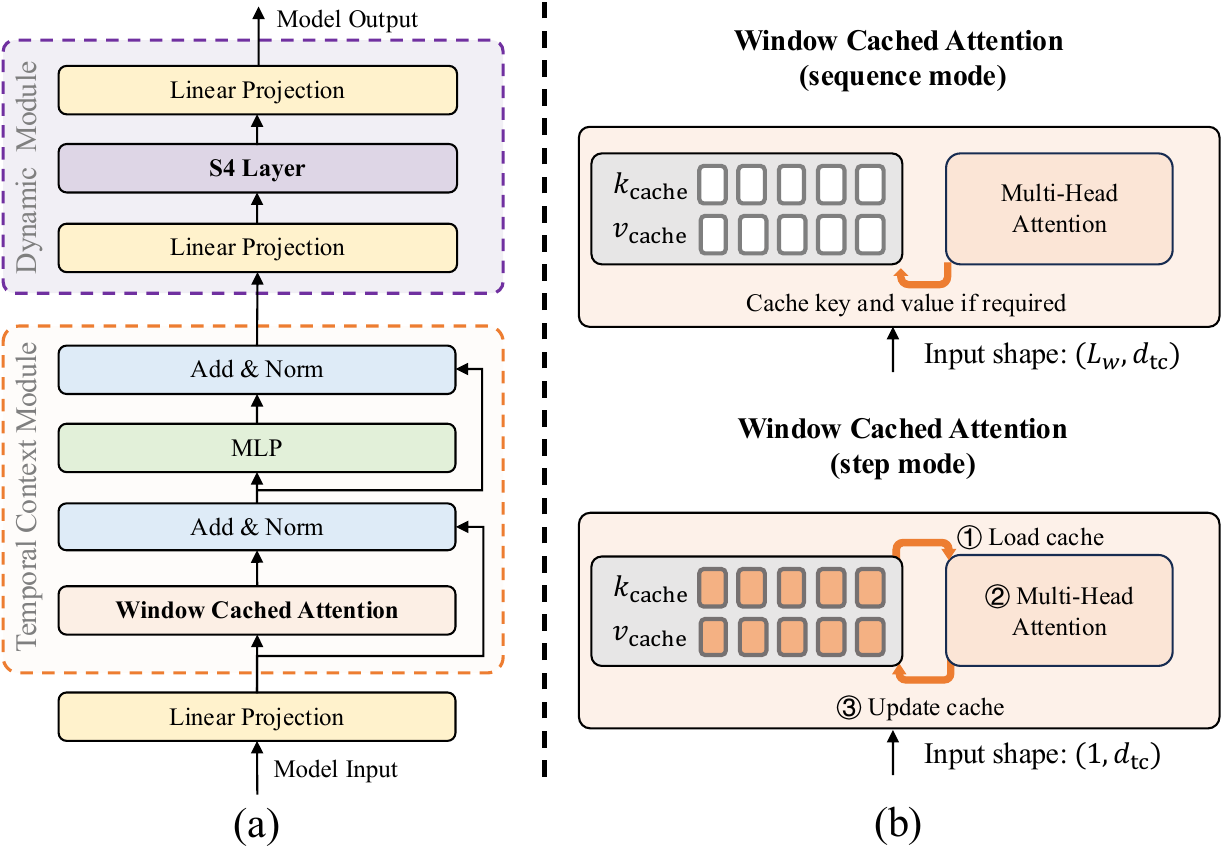}
	\caption{Model architecture and attention mechanism: (a) Architecture of the proposed WincaS4 network; (b) Two modes of Window Cached Attention.}
	\label{fig:WincaS4}
\end{figure}

\subsubsection{Architecture}
An overview of the proposed WincaS4 is presented in Fig.~\ref{fig:WincaS4}(a). The WincaS4 architecture comprises two main components: the temporal context module and the dynamic module.

The temporal context module follows the Transformer Encoder architecture~\cite{vaswani2017attention}, with the standard attention mechanism replaced by our proposed Window Cached Attention. Its primary hyperparameters include the temporal context module dimension (\( d_{\text{tc}} \)), analogous to the model dimension in standard Transformer Encoders, the number of attention heads (\( n_{\text{head}} \)), and the cache length (\(L_w\)).
Given the demonstrated effectiveness of Transformer-based architectures~\cite{zhou_informer_2021, lim_temporal_2021} in capturing cross-time dependencies, the temporal context module is responsible for capturing temporal dependencies and maintaining informative internal states for stepwise inference. As WincaS4 is designed for unbounded streaming data, no positional encoding is applied to the input of the temporal context module. Only a single temporal context module (Transformer Encoder layer) is used, without stacking multiple layers.

The dynamic module consists of two fully connected layers and an intermediate S4 layer. Its primary hyperparameter is the dynamic module dimension (\( d_{\text{dyn}} \)), specifying the number of parallel  single-input, single-output (SISO) linear state-space models (SSMs) within the S4 layer. The hidden state dimension of each SISO model is fixed at 64, following the default recommendation from the original S4 implementation. The two fully connected layers adjust the input and output dimensions of the module. The dynamic module learns to model the structural dynamics, utilizing the contextual representation from the temporal context module and the hidden states from the previous time step. Only a single S4 layer is used in the dynamic module, and no stacking of multiple dynamic modules is employed.

All parameters of WincaS4, including those of the S4 layer and attention module, are jointly learned from scratch in an end-to-end fashion during training; no components in the model are pretrained or frozen.

\subsubsection{Window Cached Attention}
Window Cached Attention is an improved attention mechanism designed to efficiently process streaming inputs in a stepwise manner by maintaining a fixed-length cache of historical key-value pairs. Unlike autoregressive text generation in large language models (LLMs), where the key-value cache expands continuously for incremental decoding~\cite{radford2019language}, WincaS4 constrains the attention history to a fixed window. This design is inspired by system observability theory, which shows that, under certain conditions, both the initial state and unknown input can be uniquely recovered once the observation window exceeds a threshold~\cite{sefati_linear_2015,poe_necessary_2023}. Therefore, we set the cache length to a fixed value, as further increasing the long-term context does not improve identifiability.

Recent methods~\cite{shazeer_fast_2019,ainslie_gqa_2023,meng_transmla_2025} have substantially improved inference speed in LLMs by reducing memory bandwidth pressure through more efficient KV cache designs. However, in our scenario, the KV cache is extremely small and does not constitute a memory bottleneck. Therefore, we use the standard KV cache to fully preserve model expressiveness.

As illustrated in Fig.~\ref{fig:WincaS4}(b), Window Cached Attention operates in two modes: sequence mode and step mode.
In sequence mode, attention is computed similarly to standard Multi-Head Attention~\cite{vaswani2017attention}, processing an input sequence of length \(L_w\). Computed key-value pairs from this mode can be cached for reuse, serving as the initial cache for step mode. Although sequence mode does not support stepwise processing, it is well suited for efficient offline training and cache initialization.

In step mode, Window Cached Attention takes a single-step input \(\boldsymbol{x}^{\text{tc}}_{k} \in \mathbb{R}^{1 \times d_{\text{tc}}}\) and computes attention using cached key-value pairs \(\boldsymbol{k}_{\text{cache}} \in \mathbb{R}^{(L_w - 1) \times d_q}\) and \(\boldsymbol{v}_{\text{cache}} \in \mathbb{R}^{(L_w - 1) \times d_v}\), which dynamically maintain the most recent \(L_w-1\) entries. Here, \(d_q\) and \(d_v\) denote the query/key and value dimensions, respectively.

As shown in Fig.~\ref{fig:WincaS4}(b), step mode operates in three stages. First, the input \(\boldsymbol{x}^{\text{tc}}_{k}\) is projected through matrices \(W_q\), \(W_k\), and \(W_v\) to obtain the query, key, and value vectors. These new key-value pairs are then concatenated with the cached entries to form an updated key-value window of length \(L_w\).

\begin{equation}
	\begin{aligned}
		Q = \boldsymbol{q}_k &= \boldsymbol{x}^{\text{tc}}_{k} W_q, \\
		K = \boldsymbol{k}_{k-L_w+1:k} &= \text{Concat}(\boldsymbol{k}_{\text{cache}}, \boldsymbol{x}^{\text{tc}}_{k} W_k), \\
		V = \boldsymbol{v}_{k-L_w+1:k} &= \text{Concat}(\boldsymbol{v}_{\text{cache}}, \boldsymbol{x}^{\text{tc}}_{k} W_v).
	\end{aligned}
\end{equation}

Here, \(\boldsymbol{q}_k \in \mathbb{R}^{1 \times d_q}\) is the query vector for the current step, while \(\boldsymbol{k}_{k-L_w+1:k} \in \mathbb{R}^{L_w \times d_q}\) and \(\boldsymbol{v}_{k-L_w+1:k} \in \mathbb{R}^{L_w \times d_v}\) are the key and value matrices over a window of \(L_w\) steps.

Next, attention scores for the current step are computed following standard scaled-dot-product attention.

\begin{equation}
	\text{Attention}(Q, K, V) = \text{softmax}\left(\frac{Q K^T}{\sqrt{d_q}}\right) V.
\end{equation}

Finally, the cache is updated by discarding the oldest entries and appending the newly computed key-value pairs, thus retaining only the most recent \(L_w - 1\) elements:

\begin{equation}
	\begin{aligned}
		\boldsymbol{k}_{\text{cache}} &= \boldsymbol{k}_{k-L_w+2:k}, \\
		\boldsymbol{v}_{\text{cache}} &= \boldsymbol{v}_{k-L_w+2:k}.
	\end{aligned}
	\label{eq:update_cache}
\end{equation}

Importantly, Window Cached Attention in step mode outputs only the result corresponding to the current time step \(k\). This caching mechanism allows the model to perform attention computations spanning the latest \(L_w\) steps without explicitly reprocessing historical inputs at each step. Consequently, layers in WincaS4 that do not involve cross-time dependencies can process data independently at each step, significantly reducing redundant computations and improving efficiency for single-step inference.

Table~\ref{tab:attn_comparison} compares Window Cached Attention (step mode) with typical approaches for processing unbounded streaming data using attention mechanisms. Encoder-style attention mechanisms process all input tokens in parallel to model cross-token dependencies, and can be further categorized into full (global; see, e.g., \cite{fan_structural_2023, liu_enhancing_2025}) and sparse (e.g., \cite{jiang_structural_2021}) connectivity patterns. These mechanisms are originally designed for offline processing, but streaming inference is enabled by applying a sliding window approach of length $L_w$ (see Section~2). Autoregressive attention (also known as causal attention) is primarily used for text generation tasks, utilizing a key-value cache to accelerate inference. For both encoder-style and autoregressive attention, standard Multi-Head Attention~\cite{vaswani2017attention} is considered to illustrate the differences in handling unbounded streaming data.

Encoder-style attention, predominantly used in response reconstruction, is KV-cache-free but recomputes attention over the historical window at each frame. Autoregressive attention, which retains an ever-growing KV cache, results in unnecessary computational and memory overhead for response reconstruction tasks. In contrast, Window Cached Attention maintains only a fixed-length KV cache, avoiding both repeated computation over the history and the unbounded context growth required by autoregressive attention.

\begin{table}[!htbp]
\centering
\caption{Representative approaches for online inference with attention mechanism.}
\label{tab:attn_comparison}
\small
\setlength{\tabcolsep}{6pt}
\renewcommand{\arraystretch}{1.16}
\begin{tabular}{@{}lccc@{}}
		\toprule
		\textbf{Type} &
		\textbf{Receptive Field}&
		\textbf{Per-frame FLOPs} &
		\textbf{Memory (KV cache)} \\
		\midrule
		Encoder-style & $L_w$ &$\mathcal{O}(L_w^2)$ & --- \\
Autoregressive & $L_k$ (growing)  & $\mathcal{O}(L_k)$ & $\mathcal{O}(L_k)$ \\
		WCA (step mode) & $L_w$  & $\mathcal{O}(L_w)$ & $\mathcal{O}(L_w)$ \\
		\bottomrule
	\end{tabular}
\end{table}

\subsubsection{S4 layer}
The S4 layer, based on the structured state-space model framework, is a nonlinear sequence-to-sequence model introduced by Gu et~al.~\cite{gu_efficiently_2022}. The S4 layer maps an input sequence \(\mathbf{u}_{1:L} \in \mathbb{R}^{L \times H} \) to an output sequence \(\mathbf{u}'_{1:L} \in \mathbb{R}^{L \times H} \) by employing a bank of independent SISO linear SSMs \cite{gu_combining_2021}, coupled with nonlinear mixing layers.

Each channel's SSM operates in a recurrent form as follows:
\begin{equation}
	\boldsymbol{h}_k = \bar{A} \boldsymbol{h}_{k-1} + \bar{B} u_k, \quad y_k = \bar{C} \boldsymbol{h}_k,
	\label{eq:ssm_recur}
\end{equation}
where \(\boldsymbol{h}_k \in \mathbb{R}^{N_{\text{s}4} \times 1}\) represents the latent state, and \(u_k\), \(y_k\), and \(N_{\text{s}4}\) denote the input, output, and dimensionality of this SSM, respectively.

Additionally, Eq.~(\ref{eq:ssm_recur}) can be expressed through a (non-circular) convolution operation \((*)\):
\begin{equation}
	y = \bar{K} * u, \quad \bar{K} = (\bar{C} \bar{B}, \bar{C} \bar{A} \bar{B}, \dots, \bar{C} \bar{A}^{L-1} \bar{B}),
\end{equation}
where \(\bar{K}\) is the convolutional kernel. This allows \(\mathbf{y}_{1:L}\) to be computed in a single forward pass via convolution, which is efficiently implemented with FFT in practice. For efficient calculation of \(\bar{K}\), structured \cite{gu_efficiently_2022} and diagonal \cite{gupta_diagonal_2022} versions of SSMs have been proposed.

The S4 layer applies an independent SSM to each dimension of the input sequence \(\mathbf{u}_{1:L}\), and both the recurrent and convolutional views can be utilized in the forward path. A nonlinear activation function is then applied to the output of each channel's SSM. Finally, a position-wise linear layer is used to mix the independent channels, producing the final output \(\mathbf{u}'_{1:L}\).

\subsubsection{Data processing modes}
\label{sec:data_processing_modes}
As introduced earlier, Window Cached Attention can operate in sequence mode and step mode to handle different input scenarios. Accordingly, WincaS4 supports both modes throughout its pipeline.

In sequence mode, WincaS4 employs Window Cached Attention in sequence mode along with the convolutional form of the S4 layer, of which the initial hidden state is always zero-initialized in this paper. It processes fixed-length sequences \(\boldsymbol{x}_{k-L_w+1:k}\) and reconstructs the corresponding response \(\boldsymbol{y}_{k-L_w+1:k}\). Similar to existing learning-based methods, sequence mode supports efficient learning from offline data through the sliding-window approach.
 Additionally, during inference, sequence mode is used to initialize both the key-value cache for Window Cached Attention and the hidden state of the S4 layer for subsequent step-mode processing.

When WincaS4 operates in step mode, it utilizes the step mode of Window Cached Attention, together with the recurrent form of the S4 layer. It continuously processes sensor measurement \(\boldsymbol{x}_{k}\) in a stepwise manner and reconstructs the corresponding response \(\boldsymbol{y}_{k}\). At each step, the hidden states \(\boldsymbol{h}_{k-1}\) of the S4 layer from time step \(k{-}1\) are required for the current computation.

\begin{algorithm}[!htbp]
	\caption{Inference process of WincaS4.}
	\label{alg:inference}
	\renewcommand{\algorithmicrequire}{\textbf{INPUTS:}}
	\renewcommand{\algorithmicensure}{\textbf{OUTPUTS:}}
	\begin{algorithmic}[1]
		\REQUIRE Streaming measurements $\boldsymbol{x}_k,\;k=1,2,\dots$
		\ENSURE  Responses $\boldsymbol{y}_{1:L_w}$ (initialization) and $\boldsymbol{y}_k$ for $k>L_w$
		\STATE Initialize empty buffer $B \leftarrow [\,]$
		\STATE Initialize $\boldsymbol{h}_{0} \gets \boldsymbol{0}$
		\STATE \texttt{cache\_ready} $\gets$ \texttt{false}
		\FOR{\textbf{each} incoming measurement $\boldsymbol{x}_k$}
		\IF{\texttt{cache\_ready} = \texttt{false}}
		\STATE Append $\boldsymbol{x}_k$ to $B$
		\IF{$|B| = L_w$}
		\STATE Reconstruct $\boldsymbol{y}_{1:L_w}$ in sequence mode
		\STATE Initialize $(\boldsymbol{k}_{\mathrm{cache}},\boldsymbol{v}_{\mathrm{cache}})$
		\STATE Extract $\boldsymbol{h}_{L_w}$ of the S4 layer as the initial hidden state for step mode
		\STATE \texttt{cache\_ready} $\gets$ \texttt{true}
		\ENDIF
		\ELSE
		\STATE Reconstruct $\boldsymbol{y}_k$ in step mode
		\STATE Update $(\boldsymbol{k}_{\mathrm{cache}},\boldsymbol{v}_{\mathrm{cache}})$
		\ENDIF
		\ENDFOR
	\end{algorithmic}
\end{algorithm}

To enable real-time response reconstruction on streaming data, WincaS4 orchestrates the two modes as follows.
During inference with streaming sensor measurements \(\boldsymbol{x}_k,\, k = 1, 2, \dots\), WincaS4 first buffers the incoming measurements until the buffer length reaches \(L_w\). Once \(L_w\) measurements have been accumulated, it applies sequence mode to reconstruct \(\boldsymbol{y}_{1:L_w}\) and to populate the key--value cache for Window Cached Attention, which then serves as the initial cache for subsequent step-mode processing.
The hidden state of S4 at step \(L_w\), obtained from this sequence-mode pass, is also stored as the initial hidden state \(\boldsymbol{h}_{L_w}\) for use in step mode.
Thereafter, the model switches to step mode for low-latency, stepwise reconstruction. At each time step \(k\), it outputs the reconstructed response \(\boldsymbol{y}_k\) and updates the cache with the latest measurement \(\boldsymbol{x}_k\). Algorithm~\ref{alg:inference} details this procedure, including cache initialization and stepwise reconstruction.
It should be noted that, due to this initialization process, WincaS4 is not applicable to scenarios requiring immediate response upon system power-up.

\begin{table}[!htbp]
\centering
\caption{Comparison of Sequence and Step Modes in WincaS4.}
\label{tab:comparison}
\small
\setlength{\tabcolsep}{7pt}
\renewcommand{\arraystretch}{1.10}
\begin{tabular}{lcc}
			\toprule
			& \textbf{Sequence Mode} & \textbf{Step Mode} \\
			\midrule
			\makecell[l]{Network Input} & \(\boldsymbol{x}_{k-L_w+1:k}\) & \(\boldsymbol{x}_{k}\) \\
			\makecell[l]{Network Output} & \(\boldsymbol{y}_{k-L_w+1:k}\) & \(\boldsymbol{y}_{k}\) \\
			\makecell[l]{Window Cached Attention} & sequence mode & step mode \\
			\makecell[l]{S4 Layer} & convolutional form & recurrent form \\
			\makecell[l]{Additional Requirements}
			& $\boldsymbol{h}_0$ (zero-initialized)
			& \(\boldsymbol{k}_{\text{cache}}, \boldsymbol{v}_{\text{cache}}, \boldsymbol{h}_{k-1}\) \\
			\bottomrule
		\end{tabular}
\end{table}

Table~\ref{tab:comparison} summarizes the key differences between the sequence and step modes of WincaS4.

\subsection{Per-frame latency}
\label{sec:latency}

This subsection derives the evolution of the per-frame latency
\(\tau(k)\) during online inference, following the procedure in
Algorithm~\ref{alg:inference}.
Throughout this discussion,
\(T_{\text{seq}}\) denotes the average inference latency in sequence mode,
\(T_{\text{step}}\) the average inference latency in step mode,
\(T_\Delta\) the sensor sampling interval, and
\(L_w\) the cache length.
We assume that \(T_{\text{seq}} > T_\Delta\) and \(T_{\text{step}} < T_\Delta\).

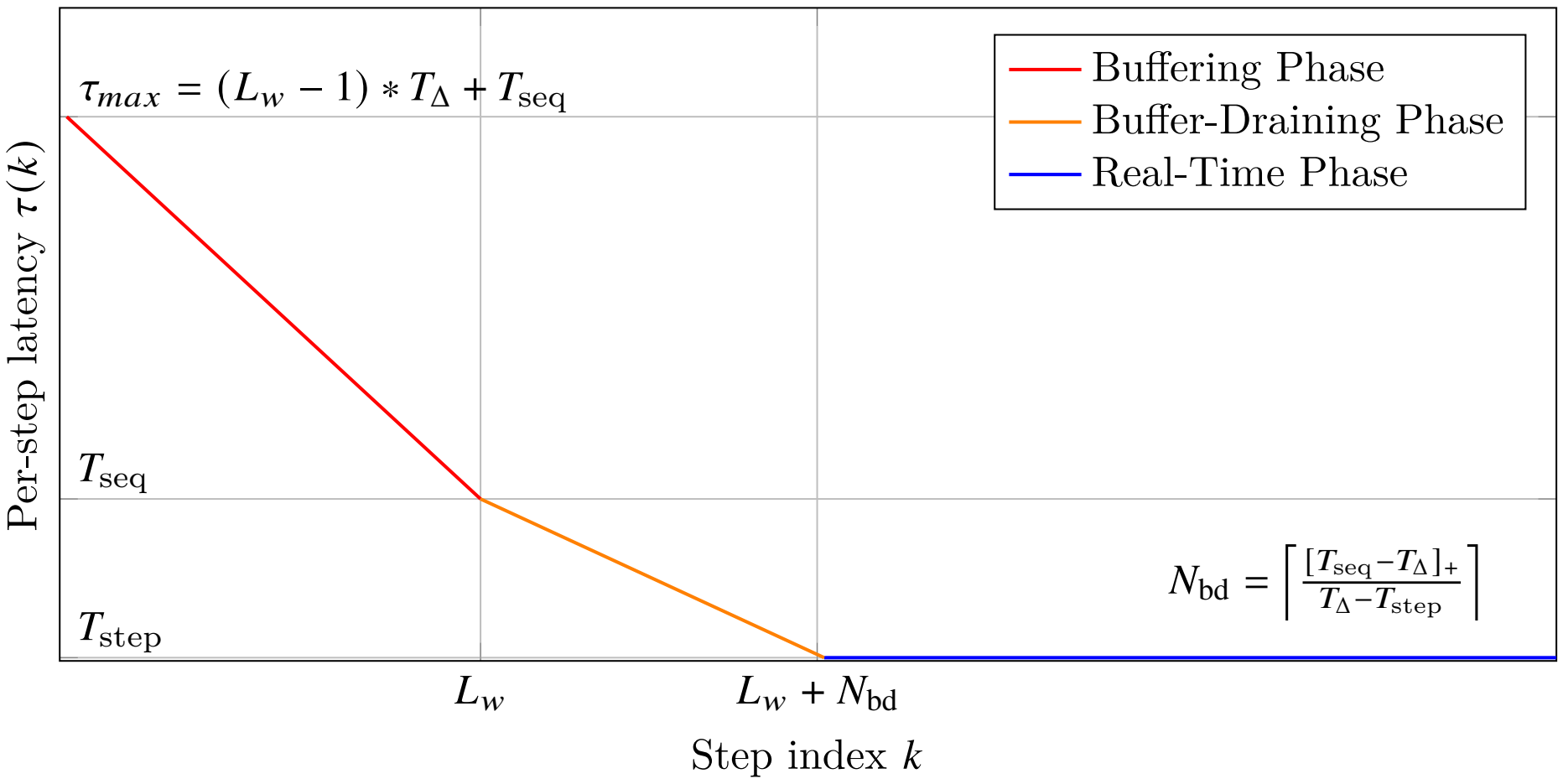
\begin{figure}[!htbp]
    \centering
    \captionsetup{skip=6.90529pt}
    \resizebox{0.75\linewidth}{!}{
\begingroup

\fontencoding{OT1}\fontfamily{lmr}\selectfont
\begin{tikzpicture}[>=stealth]
  \def\Lw{60}
  \def\Seq{1000}
  \def\Step{20}
  \def\Dt{40}
  \pgfmathtruncatemacro{\Nbd}{int((max(\Seq-\Dt,0)+\Dt-\Step-1)/(\Dt-\Step))}
  \pgfmathtruncatemacro{\Ktwo}{\Lw+\Nbd}
  \pgfmathtruncatemacro{\Kfree}{\Ktwo+1}
  \pgfmathtruncatemacro{\Ymax}{(\Lw-1)*\Dt+\Seq}
  \pgfmathtruncatemacro{\Ylast}{\Seq-\Nbd*(\Dt-\Step)}
  \begin{axis}[
    width=14cm,height=7cm,
    xmin=0,xmax=213.4,
    ymin=0,ymax=\Ymax*1.2,
    xlabel={Step index $k$},
    ylabel={Per-step latency $\tau(k)$},
    y tick label style={anchor=west,xshift=1pt,yshift=6pt},
    grid=major,
    xtick={\Lw,\Ktwo},
    xticklabels={$L_w$,$L_w+N_{\mathrm{bd}}$},
    ytick={\Step,\Seq,\Ymax},
    yticklabels={
      $T_{\text{step}}$,
      $T_{\text{seq}}$,
      $\tau_{max}=(L_w-1)*T_\Delta+T_{\text{seq}}$
    },
    legend style={at={(0.98,0.96)},anchor=north east},
    legend cell align=left
  ]
    \addplot[thick,red] coordinates {(1,\Ymax) (\Lw,\Seq)};
    \addlegendentry{Buffering Phase}
    \addplot[thick,orange] coordinates {(\Lw,\Seq) (\Ktwo,\Ylast)};
    \addlegendentry{Buffer-Draining Phase}
    \addplot[thick,blue] coordinates {(\Kfree,\Step) (213.4,\Step)};
    \addlegendentry{Real-Time Phase}
    \addplot[thick,orange,forget plot] coordinates {(\Ktwo,\Ylast) (\Kfree,\Step)};
    \node[anchor=east] at (rel axis cs:0.96,0.12)
      {$N_{\mathrm{bd}}=\left\lceil\frac{[T_{\text{seq}}-T_\Delta]_+}{T_\Delta-T_{\text{step}}}\right\rceil$};
  \end{axis}
\end{tikzpicture}%
\endgroup}
    \caption{Per-frame inference latency of WincaS4.}
    \label{fig:latency}
\end{figure}

Under these definitions, \(\tau(k)\) progresses through the three phases shown in Fig.~\ref{fig:latency}.

\textbf{Buffering Phase} (\(k \in [1,L_w]\)).
Measurements are buffered until their count reaches \(L_w\).
For the \(k\)th measurement, the latency \(\tau(k)\) consists of the window-formation time \((L_w - k)T_\Delta\) and the inference latency in sequence mode, giving
\(\tau(k) = (L_w - k)T_\Delta + T_{\text{seq}}\).

\textbf{Buffer-Draining Phase} \(\bigl(k \in [L_w+1,\,L_w+N_{\mathrm{bd}}]\bigr)\).
During sequence-mode processing, new measurements arrive and accumulate in the buffer.
The first of these arrives \(T_\Delta\) after processing begins and thus waits \(T_{\text{seq}}-T_\Delta\).
Since \(T_{\text{step}}<T_\Delta\), the waiting time decreases by \(T_\Delta-T_{\text{step}}\) per measurement until it reaches zero.
The number of measurements with a positive waiting time is
\begin{equation}
\label{eq:drain}
N_{\mathrm{bd}} =
\left\lceil \frac{[T_{\text{seq}}-T_\Delta]_+}{T_\Delta-T_{\text{step}}} \right\rceil ,
\end{equation}
where \([x]_+=\max\{x,0\}\).

\textbf{Real-Time Phase} (\(k > L_w + N_{\mathrm{bd}}\)).
After the buffer is drained, the network is synchronized with the sensor stream.
Each new measurement is reconstructed without additional waiting, giving \(\tau(k)=T_{\text{step}}\).

Consequently,
\begin{equation}
\label{eq:latency}
\tau(k)=
\begin{cases}
 (L_w-k)\,T_\Delta+T_{\text{seq}},
    & 1\le k\le L_w,\\[4pt]
 T_{\text{seq}}-(k-L_w)(T_\Delta-T_{\text{step}}),
    & L_w<k\le L_w+N_{\mathrm{bd}},\\[4pt]
 T_{\text{step}},
    & k>L_w+N_{\mathrm{bd}}.
\end{cases}
\end{equation}

The maximum latency occurs at \(k=1\) and decreases to \(T_{\text{step}}\) once the Real-Time Phase begins.

Two common deployment variations are considered to analyze their impact on system latency (see Appendix~A for details).

\textbf{More input channels.}
Increasing the number of input channels affects only the initial projection layer.
The overall system latency and phase boundaries remain essentially unchanged.

\textbf{Higher sampling rate.}
Raising the sampling rate leaves \(T_{\text{step}}\) virtually unchanged, while \(T_{\text{seq}}\) shows an overall sublinear increase with the sampling rate (assuming the window length scales proportionally).
The duration of the buffer-draining phase increases rapidly as the sampling rate approaches the real-time operational limit.

\subsection{Model training}
The model is trained in sequence mode, processing offline data using the overlapping sliding-window approach. The training data undergoes Min-Max normalization to standardize ranges. The training objective is the mean squared error (MSE) loss, and the AdamW optimizer \cite{loshchilov_decoupled_2019} is employed to enhance convergence stability and improve generalization.

\subsubsection{Normalization}
Min-Max normalization is independently applied to each dimension of the input-output data. For a given data sequence \(\boldsymbol{a}_{1:L}\), the normalization is computed using the minimum value \(\boldsymbol{a}^{\text{min}}\) and maximum value \(\boldsymbol{a}^{\text{max}}\) of each dimension across all time steps and samples:

\begin{equation}
	\boldsymbol{a}_k^{\text{norm}} = \frac{\boldsymbol{a}_k - \boldsymbol{a}^{\text{min}}}{\boldsymbol{a}^{\text{max}} - \boldsymbol{a}^{\text{min}}}.
\end{equation}

The normalization scales all dimensions into the range \([0, 1]\), reducing the risk of high-amplitude features dominating the learning process.

\subsubsection{Loss function and evaluation metrics}

The Mean Squared Error (MSE) is widely used as a loss function in multi-dimensional time-series regression tasks~\cite{xiao_gaformer_2023, nie_time_2023}. Given the predicted sequence \(\hat{\boldsymbol{y}}_{1:L}\) and ground-truth sequence \(\boldsymbol{y}_{1:L}\), the MSE is defined as:
\begin{equation}
	\text{MSE}= \frac{1}{L N_o} \sum_{k=1}^{L} \left\| \hat{\boldsymbol{y}}_{k} - \boldsymbol{y}_{k} \right\|_2^2,
\end{equation}
where \(L\) and \(N_o\) denote the sequence length and the dimensionality of the response signal, respectively.

Additionally, the Mean Absolute Error (MAE), coefficient of determination (\(R^2\)), and relative Mean Squared Error (rMSE)~\cite{zhang_missing_2024, pishro2014introduction, hyndman2006another} are employed as evaluation metrics to assess the model's accuracy:
\begin{equation}
	\text{MAE} = \frac{1}{L N_o} \sum_{k=1}^{L} \left\| \hat{\boldsymbol{y}}_{k} - \boldsymbol{y}_{k} \right\|_1,
\end{equation}
\begin{equation}
	R^2 = 1 - \frac{\sum_{k=1}^{L} \left\| \hat{\boldsymbol{y}}_k - \boldsymbol{y}_k \right\|_2^2}{\sum_{k=1}^{L} \left\| \boldsymbol{y}_k - \bar{\boldsymbol{y}} \right\|_2^2},
\end{equation}
\begin{equation}
	\text{rMSE} = \frac{\sum_{k=1}^{L} \left\| \hat{\boldsymbol{y}}_{k} - \boldsymbol{y}_{k} \right\|_2^2 }{ \sum_{k=1}^{L} \left\| \boldsymbol{y}_k \right\|_2^2 }.
\end{equation}
where \(\bar{\boldsymbol{y}}\) denotes the mean vector of \(\boldsymbol{y}_k\) across all time steps.

\section{Numerical example}

\begin{figure}[!htbp]
	\centering
	\includegraphics[width=0.88\linewidth]{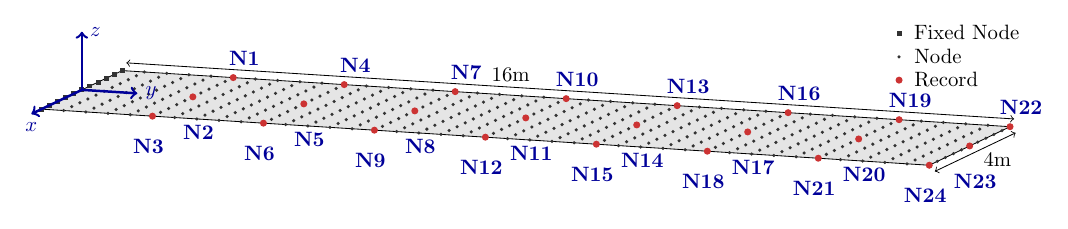}
	\caption{The Cantilever Plate.}
	\label{fig:plate}
\end{figure}

A cantilever plate (Fig.~\ref{fig:plate}) with dimensions 16\,m $\times$ 4\,m $\times$ 5\,mm (length $\times$ width $\times$ thickness) was studied. The plate was made of a lightweight aluminum alloy (Young's modulus $E = 72$\,GPa, density $\rho = 2.69 \times 10^3$\,kg/m$^3$). The coordinate system was defined with the origin at one end of the shorter edge, the $x$-axis along the width, and the $y$-axis along the length. The plate was discretized into a $40 \times 10$ uniform quadrilateral mesh (element size 0.4\,m), resulting in 400 finite elements. Fixed boundary conditions ($y = 0$) were applied, fully constraining the corresponding nodes. For subsequent model training and validation, only the displacements of the red nodes in Fig.~\ref{fig:plate} were recorded.

Modal analysis was performed using FEA, with the first eight natural frequencies summarized in Table \ref{tab:modal_frequencies}.

\begin{table}[!htbp]
\centering
\caption{The first eight modal frequencies of the numerical cantilever plate.}
\label{tab:modal_frequencies}
\small
\setlength{\tabcolsep}{6pt}
\renewcommand{\arraystretch}{1.1}
\begin{tabular}{ccccccccc}
		\toprule
Order & 1st & 2nd & 3rd & 4th & 5th & 6th & 7th & 8th \\
		\midrule
Frequency (Hz) & 0.032 & 0.203 & 0.259 & 0.572 & 0.800 & 1.132 & 1.411 & 1.890 \\
		\bottomrule
	\end{tabular}
\end{table}

\subsection{Data generation}
A quasi-periodic excitation signal with an added random component is applied perpendicular to the surface of the cantilever plate.
The excitation signal is defined as:
\begin{equation}
	u_n(t) = u_A(t) + n_{\text{bp}}(t, \alpha),
	\label{eq:excitation_un}
\end{equation}
where \( u_A(t) \) is the quasi-periodic signal, and \( n_{\text{bp}}(t, \alpha) \) is white noise filtered by a 4th-order Butterworth low-pass filter with a cutoff frequency of 2~Hz. The parameter \(\alpha\), referred to as the random signal power ratio, represents the ratio of the power of \( n_{\text{bp}}(t, \alpha) \) to that of \( u_A(t) \). For example, \(\alpha = 0.3\) indicates that the power of \( n_{\text{bp}}(t, \alpha) \) is 30\% of the power of \( u_A(t) \).

The quasi-periodic signal \(u_A(t)\) is defined as:
\begin{equation}
	u_A(t) = \sum_{i=1}^{3} A_i \sin(2\pi f_i t + \phi_i),
	\label{eq:excitation_uA}
\end{equation}
where \( A_i \), \( f_i \), and \( \phi_i \) are the amplitude, frequency, and phase of the \(i\)-th component.

The dynamic simulation of the cantilever plate is performed under various scenarios, including different excitation locations and different values of the random signal power ratio \(\alpha\). However, the parameters of \( u_A(t) \) and the general structure of the data remain consistent across simulations.

The chosen frequencies for \( u_A(t) \) are \( f_1 = 1/\sqrt{5} \), \( f_2 = 1 \), and \( f_3 = \sqrt{13} \), with corresponding amplitudes \( A_1 = 150 \), \( A_2 = 100 \), and \( A_3 = 100 \).
The initial phases \(\phi_i\) for each simulation are independently and randomly generated, ensuring that the excitation signals are different for every simulation.

For each scenario, 20 simulations are conducted, each lasting 400\,s with a time step of \( 0.02\ \text{s} \), resulting in \( 50\ \text{Hz} \times 400\ \text{s} = 20{,}000\ \text{steps} \) per simulation. At each time step, only the displacements in the \( z \)-direction at the red nodes labeled N1 to N24 in Fig.~\ref{fig:plate} are recorded.
Thus, the dataset for each scenario contains \( 20 \times 20{,}000 \times 24 = 9{,}600{,}000 \) data points. For each scenario, the dataset is divided into training and testing sets following an 8:2 ratio, with 16 simulations for training and the remaining 4 simulations for validation and testing.

\subsection{Implementation details}
The training and evaluation of the network were conducted on a platform equipped with an NVIDIA RTX 4090 GPU (24~GB memory), a 13th Gen Intel Core i9-13900K processor (3.00~GHz), and 64~GB of RAM. PyTorch 2.1.1, with CUDA 11.8 for GPU acceleration, was used as the deep learning framework.

The model parameters used in this paper are summarized in Table~\ref{tab:parameters}. Specifically, \(L_w\) is set to 1000 (corresponding to 20\,s at a sampling rate of 50\,Hz), which is longer than half the period of the first vibrational mode, ensuring sufficient temporal coverage to capture vibrational modes. Notably, \(L_w\) is used during training as the sliding window length with a stride of 100 (2\,s), and during inference as the cache length for Window Cached Attention.

\begin{table}[!htbp]
\centering
\caption{Summary of Key Parameters in the WincaS4 Model.}
\label{tab:parameters}
\small
\setlength{\tabcolsep}{7pt}
\renewcommand{\arraystretch}{1.1}
\begin{tabular}{lcc}
		\toprule
		\textbf{Parameters}           & \textbf{Description}                           & \textbf{Value} \\
		\midrule
		$L_w$                        & Window length / Cache length                   & 1000  \\
		$d_{\text{tc}}$             & Module dimension (temporal context module)            & 128         \\
		$n_{\text{head}}$            & Number of heads in Window Cached Attention                         & 8      \\
		$d_{\text{dyn}}$             & Module dimension (dynamic module)             & 512         \\
		\bottomrule
	\end{tabular}
\end{table}

\subsection{Results}
The BiLSTM network \cite{lu_reconstruction_2023} and the CNN-BiGRU network \cite{huang_reconstruction_2024} served as baseline models due to their high accuracy in response reconstruction tasks, as highlighted in a recent review \cite{zhang_missing_2024}. The BiLSTM network consists of two LSTM layers operating in opposite directions, enabling the model to capture both past and future contexts. A dropout layer follows these LSTM layers to prevent overfitting. The optimal parameter settings from \cite{lu_reconstruction_2023} were adopted, with each LSTM layer consisting of 256 neurons and a dropout rate of 0.2.

The CNN-BiGRU network combines convolutional layers with a bidirectional GRU and employs a squeeze-and-excitation mechanism to optimize feature channels for enhanced data reconstruction. The original implementations in \cite{huang_reconstruction_2024} were followed.

In addition, we introduced Attn-BiLSTM for comparison. The only difference between Attn-BiLSTM and WincaS4 is that Attn-BiLSTM replaces the S4 layer with a BiLSTM (256 neurons). Due to the bidirectional structure of BiLSTM, Attn-BiLSTM does not support stepwise processing during inference.

All baseline models were trained using the overlapping sliding-window approach with a window length of 1000 and a stride of 100, similar to WincaS4. For inference of the baseline models, the stride was set to 1000, resulting in a non-overlapping sliding-window approach. WincaS4 inference followed the procedure described in Algorithm~\ref{alg:inference}.
For each case, the training process was run for 200 epochs to ensure sufficient convergence, and was repeated six times. The best result, based on the lowest validation loss, was reported for both WincaS4 and the baseline models.

\subsubsection{Reconstruction results}

Fourteen cases were studied to validate the model's performance, with response data generated using the force defined in Eq.~(\ref{eq:excitation_un}). For Cases~1--9, the excitation was applied at \((0.8\,\mathrm{m},\,4\,\mathrm{m})\), with random signal power ratios \(\alpha\) ranging from 0 to 0.6 and varying numbers of input channels (\(N_i\)). For Cases~10--14, the excitation location was changed to \((0.8\,\mathrm{m},\,10\,\mathrm{m})\), with \(\alpha\) from 0 to 1.2 and \(N_i = 2\).

Input channels included displacements at: (1) \(N_i = 3\): N9, N13, N20; (2) \(N_i = 2\): N4, N17; (3) \(N_i = 1\): N7.
The network output corresponds to the displacements of all nodes, from N1 to N24.
Notably, cases with fewer input channels and larger \(\alpha\) constitute the most challenging scenarios for accurate response reconstruction, as the networks must reconstruct high-dimensional responses from low-dimensional input signals generated under random excitation.

\begin{table}[!htbp]
\centering
\caption{Performance comparison of WincaS4, BiLSTM, Attn-BiLSTM, and CNN-BiGRU.}
\label{tab:model_comparison}
\footnotesize
\setlength{\tabcolsep}{3.1pt}
\renewcommand{\arraystretch}{1.04}
\begin{tabular*}{\linewidth}{@{\extracolsep{\fill}}ccccccccccc@{}}
\toprule
\multirow{2}{*}{Case} & \multirow{2}{*}{$\alpha$} & \multirow{2}{*}{$N_i$} & \multicolumn{4}{c}{WincaS4} & \multicolumn{4}{c}{BiLSTM~\cite{lu_reconstruction_2023}} \\
\cmidrule(lr){4-7}\cmidrule(lr){8-11}
& & & MSE & MAE & $R^2$ (\%) & rMSE & MSE & MAE & $R^2$ (\%) & rMSE \\
\midrule
1 & 0 & 3 & 2.91e\textminus{}5 & 3.83e\textminus{}3 & 99.82 & 1.05e\textminus{}4 & 2.08e\textminus{}5 & 2.02e\textminus{}3 & 99.86 & 7.57e\textminus{}5 \\
2 & 0 & 2 & 6.74e\textminus{}5 & 5.52e\textminus{}3 & 99.53 & 2.46e\textminus{}4 & 6.04e\textminus{}5 & \textbf{2.39e\textminus{}3} & 99.59 & 2.20e\textminus{}4 \\
3 & 0 & 1 & 1.43e\textminus{}4 & 7.54e\textminus{}3 & \textbf{99.15} & 5.17e\textminus{}4 & \textbf{1.34e\textminus{}4} & 6.26e\textminus{}3 & 99.08 & \textbf{4.88e\textminus{}4} \\
\addlinespace[2pt]
4 & 0.3 & 3 & \textbf{1.91e\textminus{}5} & \textbf{3.32e\textminus{}3} & \textbf{99.90} & \textbf{7.30e\textminus{}5} & 3.42e\textminus{}5 & 3.87e\textminus{}3 & 99.82 & 1.30e\textminus{}4 \\
5 & 0.3 & 2 & \textbf{1.74e\textminus{}5} & \textbf{3.20e\textminus{}3} & \textbf{99.91} & \textbf{6.61e\textminus{}5} & 1.06e\textminus{}4 & 6.48e\textminus{}3 & 99.44 & 4.04e\textminus{}4 \\
6 & 0.3 & 1 & 1.20e\textminus{}4 & 8.25e\textminus{}3 & 99.37 & 4.56e\textminus{}4 & 4.39e\textminus{}4 & 1.56e\textminus{}2 & 97.64 & 1.68e\textminus{}3 \\
\addlinespace[2pt]
7 & 0.6 & 3 & \textbf{1.26e\textminus{}5} & \textbf{2.87e\textminus{}3} & \textbf{99.93} & \textbf{4.82e\textminus{}5} & 3.69e\textminus{}5 & 3.81e\textminus{}3 & 99.80 & 1.41e\textminus{}4 \\
8 & 0.6 & 2 & \textbf{2.97e\textminus{}5} & \textbf{4.00e\textminus{}3} & \textbf{99.84} & \textbf{1.13e\textminus{}4} & 1.08e\textminus{}4 & 6.39e\textminus{}3 & 99.43 & 4.12e\textminus{}4 \\
9 & 0.6 & 1 & \textbf{1.46e\textminus{}4} & \textbf{9.35e\textminus{}3} & \textbf{99.24} & \textbf{5.55e\textminus{}4} & 4.12e\textminus{}4 & 1.50e\textminus{}2 & 97.79 & 1.57e\textminus{}3 \\
\addlinespace[2pt]
10 & 0.0 & 2 & \textbf{4.93e\textminus{}5} & 4.62e\textminus{}3 & \textbf{99.65} & \textbf{1.80e\textminus{}4} & 5.96e\textminus{}5 & \textbf{2.41e\textminus{}3} & 99.59 & 2.17e\textminus{}4 \\
11 & 0.3 & 2 & \textbf{4.04e\textminus{}5} & 5.07e\textminus{}3 & \textbf{99.79} & \textbf{1.54e\textminus{}4} & 1.10e\textminus{}4 & 6.47e\textminus{}3 & 99.42 & 4.21e\textminus{}4 \\
12 & 0.6 & 2 & \textbf{4.70e\textminus{}5} & 5.87e\textminus{}3 & \textbf{99.75} & \textbf{1.79e\textminus{}4} & 9.94e\textminus{}5 & 6.08e\textminus{}3 & 99.47 & 3.79e\textminus{}4 \\
13 & 0.9 & 2 & \textbf{2.83e\textminus{}5} & \textbf{3.71e\textminus{}3} & \textbf{99.85} & \textbf{1.08e\textminus{}4} & 1.01e\textminus{}4 & 5.91e\textminus{}3 & 99.47 & 3.86e\textminus{}4 \\
14 & 1.2 & 2 & \textbf{5.53e\textminus{}5} & \textbf{5.69e\textminus{}3} & \textbf{99.70} & \textbf{2.11e\textminus{}4} & 1.06e\textminus{}4 & 6.21e\textminus{}3 & 99.44 & 4.06e\textminus{}4 \\
\bottomrule
\end{tabular*}
\par\vspace{8pt}
\begin{tabular*}{\linewidth}{@{\extracolsep{\fill}}ccccccccccc@{}}
\toprule
\multirow{2}{*}{Case} & \multirow{2}{*}{$\alpha$} & \multirow{2}{*}{$N_i$} & \multicolumn{4}{c}{Attn-BiLSTM} & \multicolumn{4}{c}{CNN-BiGRU~\cite{huang_reconstruction_2024}} \\
\cmidrule(lr){4-7}\cmidrule(lr){8-11}
& & & MSE & MAE & $R^2$ (\%) & rMSE & MSE & MAE & $R^2$ (\%) & rMSE \\
\midrule
1 & 0 & 3 & \textbf{1.54e\textminus{}5} & \textbf{1.59e\textminus{}3} & \textbf{99.89} & \textbf{5.63e\textminus{}5} & 2.42e\textminus{}4 & 1.04e\textminus{}2 & 98.27 & 8.83e\textminus{}4 \\
2 & 0 & 2 & \textbf{5.28e\textminus{}5} & 2.61e\textminus{}3 & \textbf{99.63} & \textbf{1.93e\textminus{}4} & 1.04e\textminus{}4 & 5.17e\textminus{}3 & 99.29 & 3.78e\textminus{}4 \\
3 & 0 & 1 & 1.39e\textminus{}4 & \textbf{5.86e\textminus{}3} & 99.07 & 5.05e\textminus{}4 & 2.38e\textminus{}4 & 1.04e\textminus{}2 & 98.31 & 8.67e\textminus{}4 \\
\addlinespace[2pt]
4 & 0.3 & 3 & 8.25e\textminus{}5 & 6.09e\textminus{}3 & 99.56 & 3.15e\textminus{}4 & 5.24e\textminus{}4 & 1.59e\textminus{}2 & 97.18 & 2.00e\textminus{}3 \\
5 & 0.3 & 2 & 9.87e\textminus{}5 & 5.77e\textminus{}3 & 99.48 & 3.76e\textminus{}4 & 3.42e\textminus{}4 & 1.32e\textminus{}2 & 98.18 & 1.31e\textminus{}3 \\
6 & 0.3 & 1 & \textbf{1.05e\textminus{}4} & \textbf{7.17e\textminus{}3} & \textbf{99.44} & \textbf{4.00e\textminus{}4} & 5.24e\textminus{}4 & 1.57e\textminus{}2 & 97.19 & 2.00e\textminus{}3 \\
\addlinespace[2pt]
7 & 0.6 & 3 & 3.92e\textminus{}5 & 4.07e\textminus{}3 & 99.79 & 1.50e\textminus{}4 & 3.82e\textminus{}4 & 1.35e\textminus{}2 & 97.96 & 1.46e\textminus{}3 \\
8 & 0.6 & 2 & 6.64e\textminus{}5 & 5.07e\textminus{}3 & 99.65 & 2.54e\textminus{}4 & 4.65e\textminus{}4 & 1.53e\textminus{}2 & 97.52 & 1.77e\textminus{}3 \\
9 & 0.6 & 1 & 1.96e\textminus{}4 & 1.14e\textminus{}2 & 98.96 & 7.47e\textminus{}4 & 4.98e\textminus{}4 & 1.53e\textminus{}2 & 97.32 & 1.90e\textminus{}3 \\
\addlinespace[2pt]
10 & 0.0 & 2 & 5.40e\textminus{}5 & 2.78e\textminus{}3 & 99.62 & 1.97e\textminus{}4 & 1.30e\textminus{}4 & 6.54e\textminus{}3 & 99.10 & 4.74e\textminus{}4 \\
11 & 0.3 & 2 & 6.00e\textminus{}5 & \textbf{4.84e\textminus{}3} & 99.68 & 2.29e\textminus{}4 & 5.55e\textminus{}4 & 1.60e\textminus{}2 & 97.02 & 2.12e\textminus{}3 \\
12 & 0.6 & 2 & 8.17e\textminus{}5 & \textbf{5.76e\textminus{}3} & 99.56 & 3.12e\textminus{}4 & 4.37e\textminus{}4 & 1.44e\textminus{}2 & 97.66 & 1.67e\textminus{}3 \\
13 & 0.9 & 2 & 1.04e\textminus{}4 & 5.92e\textminus{}3 & 99.45 & 3.97e\textminus{}4 & 4.13e\textminus{}4 & 1.42e\textminus{}2 & 97.79 & 1.58e\textminus{}3 \\
14 & 1.2 & 2 & 1.02e\textminus{}4 & 5.92e\textminus{}3 & 99.46 & 3.88e\textminus{}4 & 2.97e\textminus{}4 & 1.22e\textminus{}2 & 98.42 & 1.14e\textminus{}3 \\
\bottomrule
\end{tabular*}
\end{table}

Table~\ref{tab:model_comparison} presents the performance metrics of WincaS4 and the baseline models. WincaS4 achieves the best overall performance and particularly excels in challenging cases (e.g., Cases~4--9, 11--14). Even in cases where WincaS4 does not achieve the top performance---typically those with more input channels and deterministic excitation---its results remain comparable to the best-performing model. Compared to the baselines, WincaS4 consistently achieves accurate results across various conditions.

For Cases~1--9, the baseline models (BiLSTM and CNN-BiGRU) exhibit a marked drop in accuracy as the number of input channels decreases, whereas WincaS4 and Attn-BiLSTM are less affected and maintain relatively high reconstruction accuracy.

\begin{figure}[!htbp]
	\centering
	\includegraphics[width=0.95\linewidth]{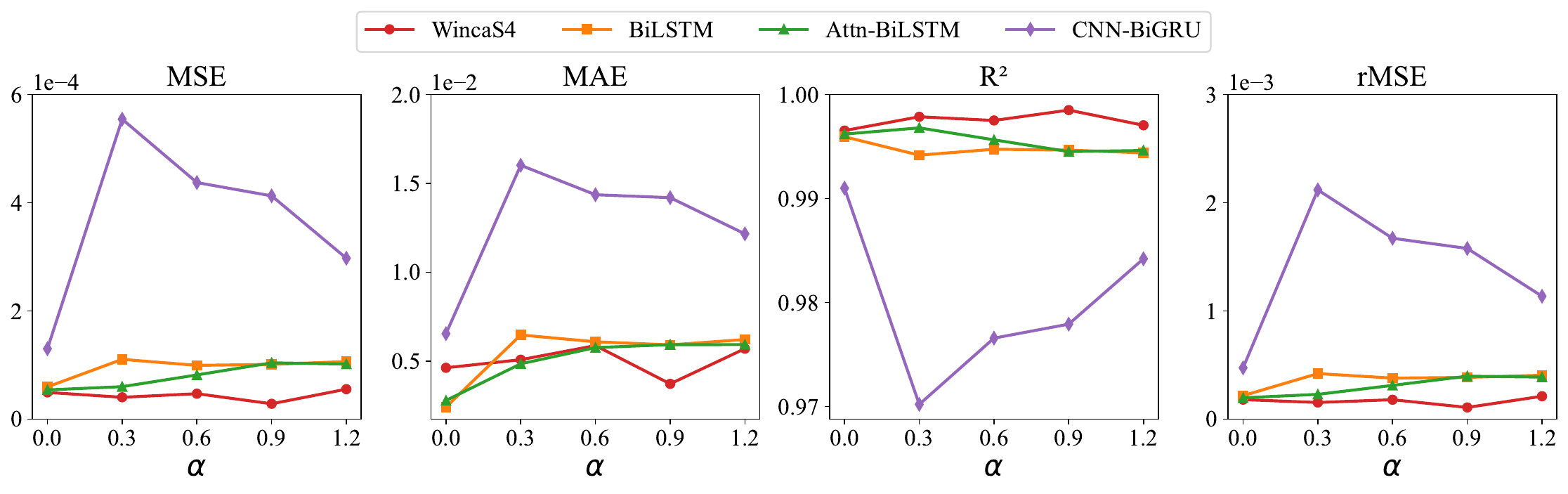}
	\caption{Comparison of model performance under varying random signal power ratios.}
	\label{fig:line_chart_var_noise}
\end{figure}

Cases~10--14 examine the impact of varying \(\alpha\) values on reconstruction accuracy, as illustrated in Fig.~\ref{fig:line_chart_var_noise}. The results show that WincaS4 remains robust against increasing uncertainty in the excitation force, whereas the performance of the other models deteriorates as the random component becomes more dominant. In particular, BiLSTM and CNN-BiGRU exhibit a sharp decline in accuracy when the excitation shifts from deterministic (Case~10) to stochastic (Case~11). Attn-BiLSTM, which shares a similar architecture with WincaS4, is relatively less sensitive but still shows a gradual decrease as \(\alpha\) increases.

In Table~\ref{tab:model_comparison}, CNN-BiGRU consistently yields lower accuracy, likely due to its limited capacity for modeling cross-dimensional dependencies: its 1D convolutional layers are limited in capturing inter-variable relationships, resulting in an over-reliance on the GRU for integrating information across variables and time. This architectural limitation is particularly pronounced in challenging scenarios, which require comprehensive context modeling in both the temporal and spatial (cross-variable) domains in order to learn the underlying structural dynamics. As a result, the performance gap between CNN-BiGRU and other models becomes especially evident when observations are low-rank or the excitation is stochastic (e.g., Case~2 vs. Case~3; Case~11 vs. Case~10).

\begin{figure}[!htbp]
	\centering
	\includegraphics[width=1\linewidth]{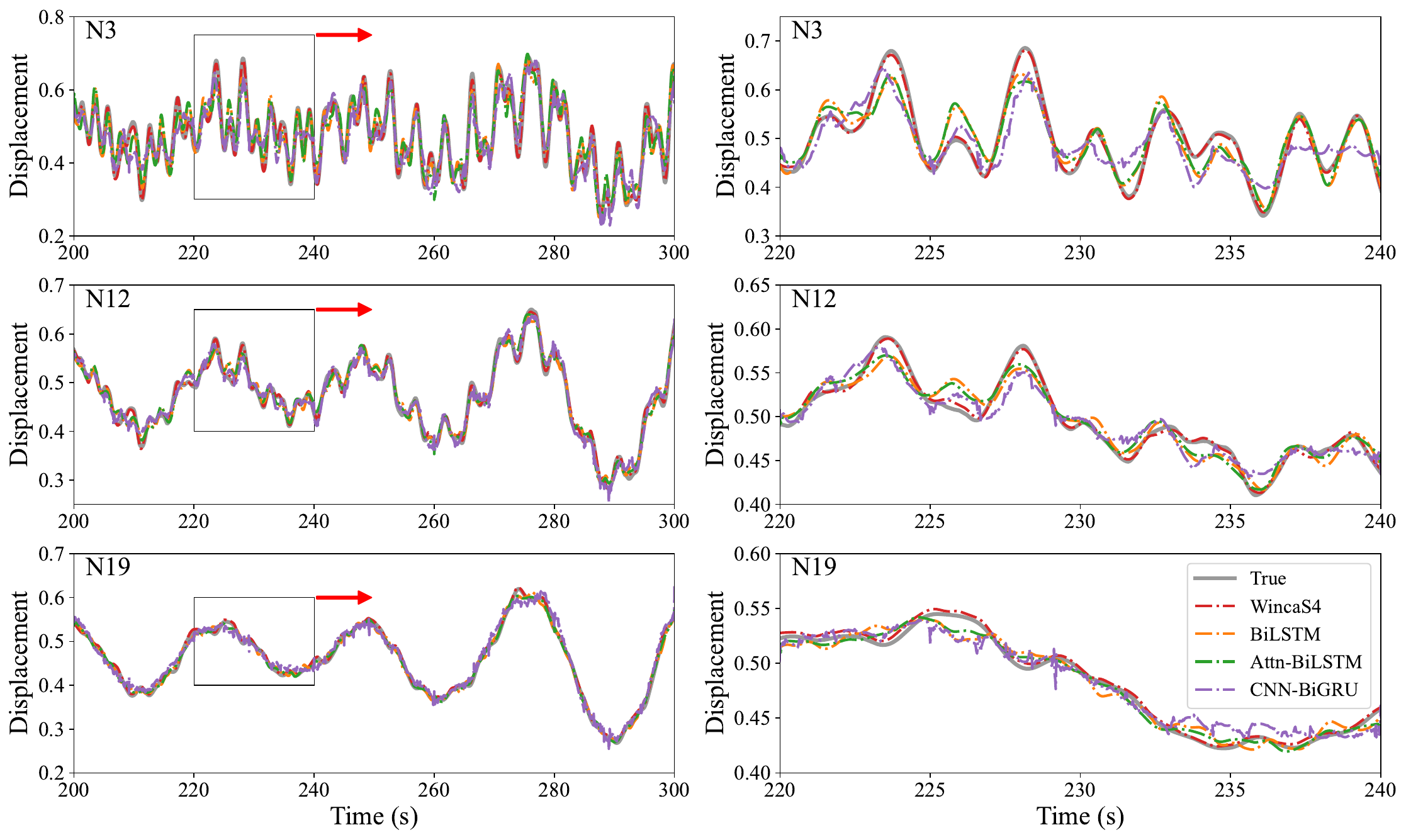}
	\caption{Comparison of reconstructed responses in nodes N3, N12, N19.}
	\label{fig:comparison1}
\end{figure}

For a more intuitive comparison, we selected output channels N3, N12, and N19 in Case~5 for a detailed illustration, corresponding to the first, second, and third rows in Fig.~\ref{fig:comparison1}. The first column of the figure presents comparisons between the true responses and those reconstructed by WincaS4, BiLSTM, Attn-BiLSTM and CNN-BiGRU over the interval of 200--300\,s. The second column zooms in on 220--240\,s to show local comparison details. As seen in Fig.~\ref{fig:comparison1}, WincaS4 demonstrates superior reconstruction performance, effectively capturing both the amplitude and phase variations in the true responses, whereas the other three models exhibit clear discrepancies, especially when the response amplitude changes drastically.

\begin{figure}[!htbp]
	\centering
	\includegraphics[width=1\linewidth]{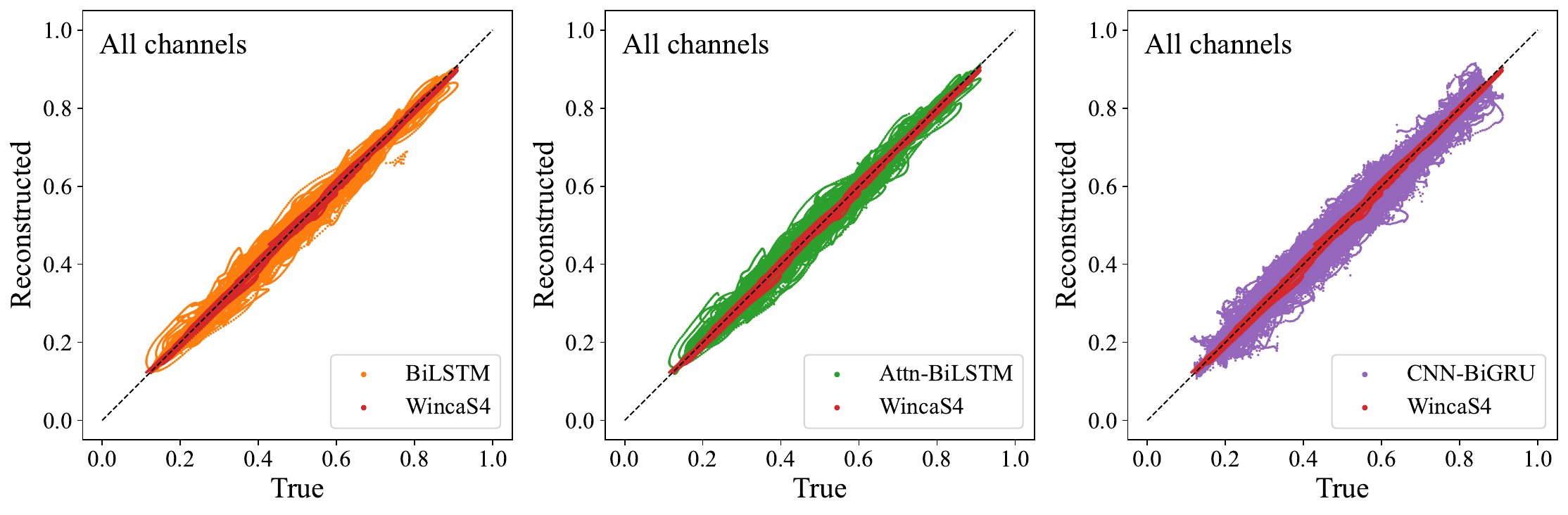}
	\caption{Parity plots comparing WincaS4 with other models for all output channels.}
	\label{fig:comparison2}
\end{figure}

Fig.~\ref{fig:comparison2} shows the parity plots of WincaS4 and the other models in Case~5 for all output channels. Overall, the reconstructed responses of WincaS4 are highly consistent with the true values and clearly outperform the other three models, indicating that WincaS4 achieves high accuracy across all output channels, rather than only the three channels displayed in Fig.~\ref{fig:comparison1}.

\FloatBarrier
\subsubsection{Per-frame latency}
Case~7 in Table~\ref{tab:model_comparison} was selected to evaluate the per-frame latency of WincaS4 inference.
As mentioned before, the cache length of WincaS4 is set to \(L_w = 1000\) (20~s), which is also the window length used by the baseline models.

\begin{figure}[!htbp]
	\centering
	\includegraphics[width=1\linewidth]{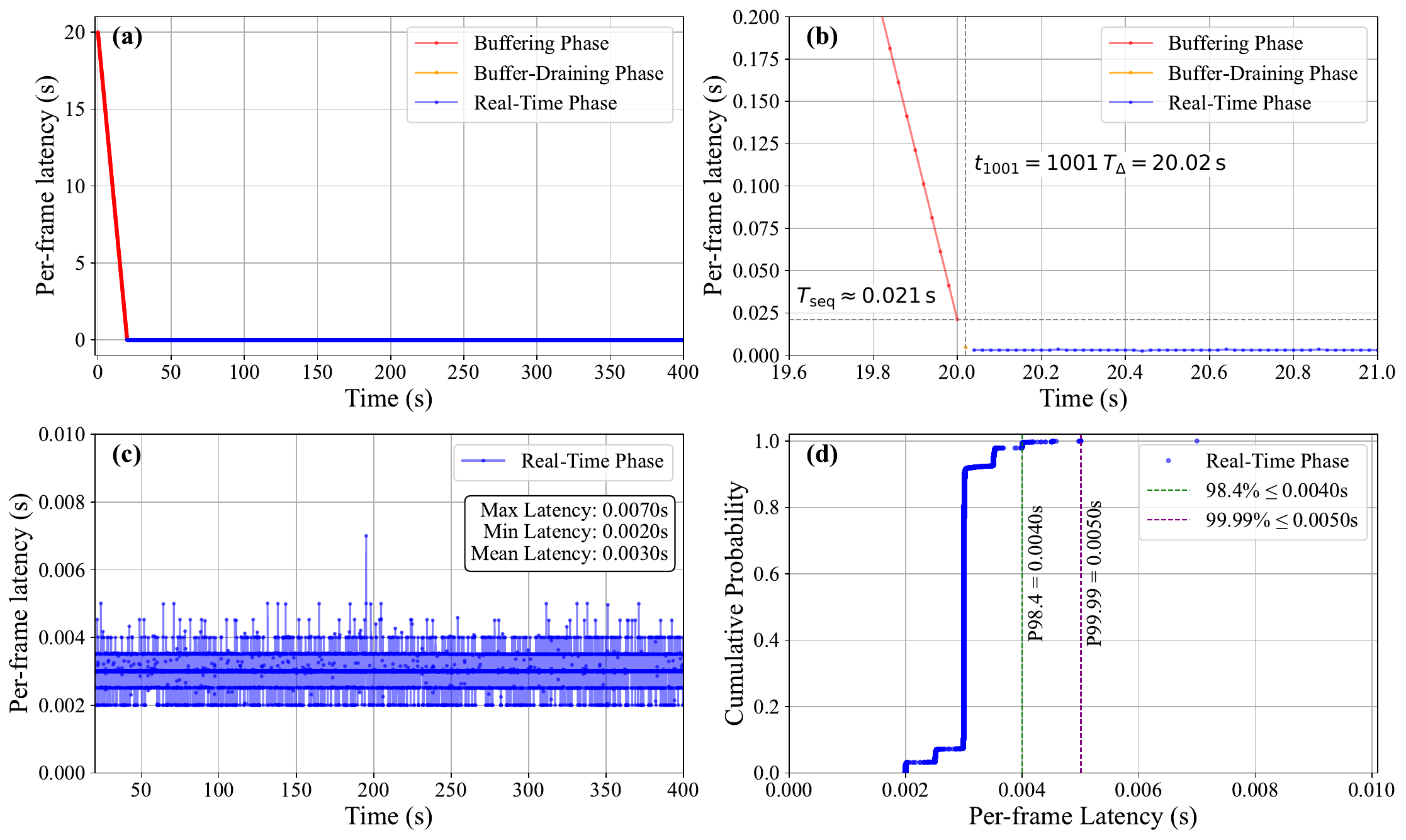}
	\caption{Per-frame latency of WincaS4 inference at a 50~Hz sampling rate;
		(a) per-frame latency throughout WincaS4 inference;
		(b) transition from the buffering phase to the real-time phase;
		(c) per-frame latency in the real-time phase;
		(d) CDF of per-frame latency in the real-time phase.}
	\label{fig:latency2}
\end{figure}

In this setting, the average inference latencies of WincaS4 and the baseline models are as follows:
0.0030~s for WincaS4 in step mode, 0.0224~s for BiLSTM, 0.0246~s for Attn-BiLSTM, and 0.0230~s for CNN-BiGRU.
Among them, Attn-BiLSTM shares a similar architecture with WincaS4 but employs a bidirectional recurrent layer. This design allows the model to better capture temporal dependencies, but at the cost of stepwise (causal) inference ability. Thus, Attn-BiLSTM must use a sliding-window approach during inference, and its inference speed degrades significantly, causing the latency to exceed the 0.02~s sampling interval. The same limitation also applies to the other models (BiLSTM and CNN-BiGRU), so none of them are capable of real-time reconstruction.

While simple streaming RNNs do not achieve adequate accuracy for practical response reconstruction tasks, we report the latency of a streaming LSTM, whose average per-frame latency is 0.127~ms, as a standard reference in modern deep learning; see Appendix~B for more details.

The per-frame latency during WincaS4 inference is illustrated in Fig.~\ref{fig:latency2}. Panel~(a) shows the latency over a 400-second sequence from Case~7. Panel~(b) highlights the evolution of latency across the buffering, buffer-draining, and real-time phases. As shown in Eq.~(\ref{eq:latency}), the per-frame latency at the end of the buffering phase equals the sequence-mode inference latency \(T_{\text{seq}}\), as indicated in the figure. The dashed vertical line at 20.02~s marks the sampling time of the last point shown in orange.

Panel~(c) shows the per-frame latency in the real-time phase, where WincaS4 achieves real-time reconstruction by processing streaming sensor data with an average latency of 0.0030~s, which is only 15\% of the 0.02~s sampling interval. The maximum observed latency is 0.007~s. Panel~(d) presents the cumulative distribution function (CDF) of the per-frame latency in the real-time phase. It indicates that 99.99\% of latencies fall below 0.0050~s. This result demonstrates WincaS4's reliable low-latency performance for real-time response reconstruction.

\subsubsection{Temporal stability of reconstruction error}

Although Window Cached Attention avoids error accumulation by always using the most recent fixed-length context, the S4 hidden state is propagated step by step and could, in principle, accumulate errors over long sequences.
To verify WincaS4's resistance to error accumulation, we tested the model from Case~7 on an extended 8000-s sequence. Apart from the longer duration, this test sequence used the same simulation parameters as in Case~7. We also evaluated BiLSTM for comparison.

\begin{figure}[!htbp]
	\centering
	\includegraphics[width=0.96\linewidth]{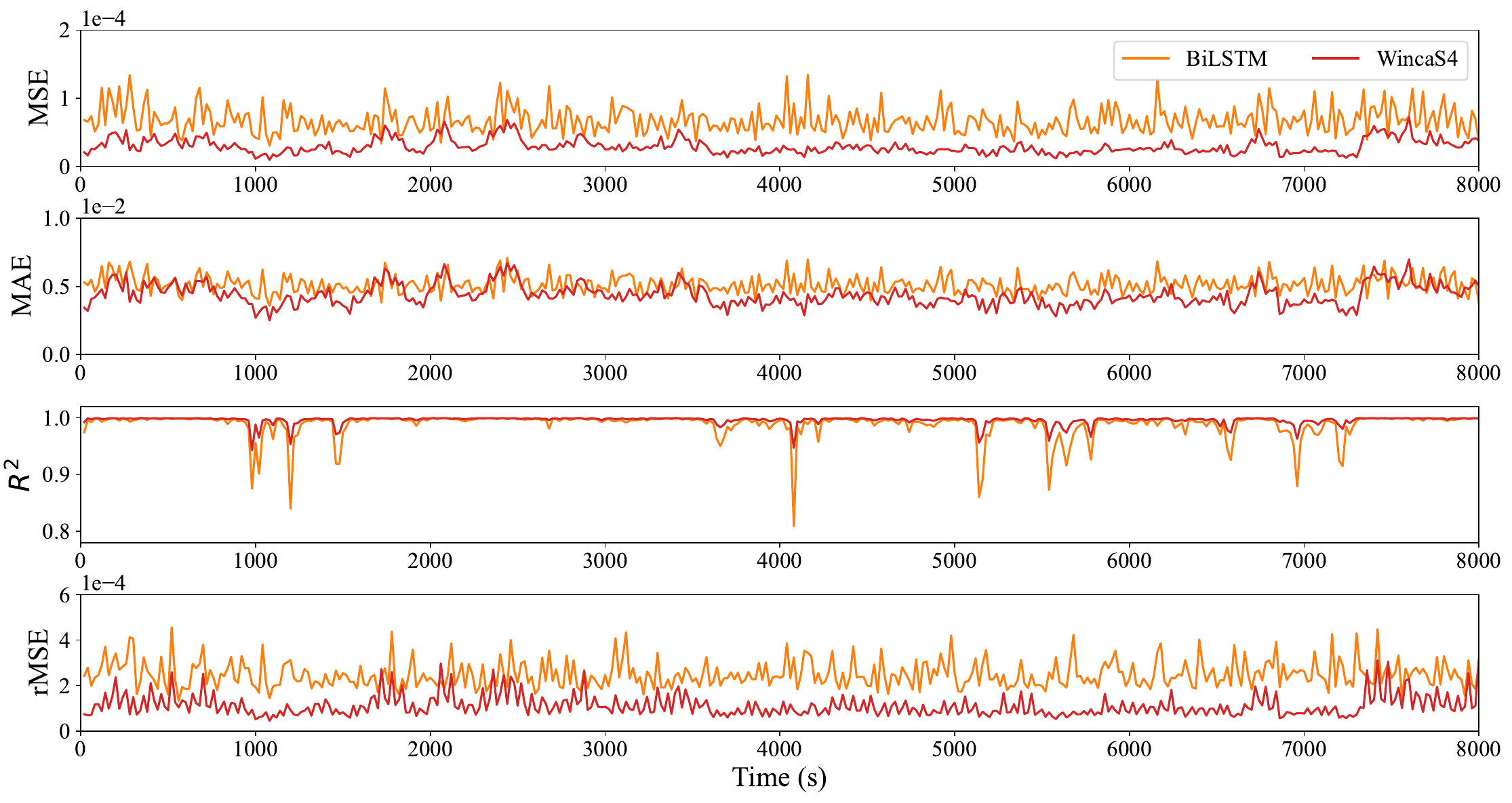}
	\caption{Model reconstruction accuracy over an 8000-s sequence.}
	\label{fig:long_sequence}
\end{figure}

The entire 8000-s sequence was processed using the same inference approaches as described previously: a non-overlapping sliding-window approach for BiLSTM, and the continuous, stepwise processing outlined in Algorithm~\ref{alg:inference} for WincaS4. To visualize the evolution of reconstruction accuracy over time, we segmented the reconstruction results into 20-second intervals and computed MSE, MAE, $R^2$, and rMSE for each segment.

Fig.~\ref{fig:long_sequence} shows that WincaS4 consistently outperforms BiLSTM, with occasional brief intervals where BiLSTM performs comparably. More importantly, WincaS4's reconstruction accuracy remains stable throughout the sequence, indicating no error accumulation.

\section{Experimental study}
\begin{figure}[!htbp]
	\centering
	\includegraphics[width=0.86\linewidth]{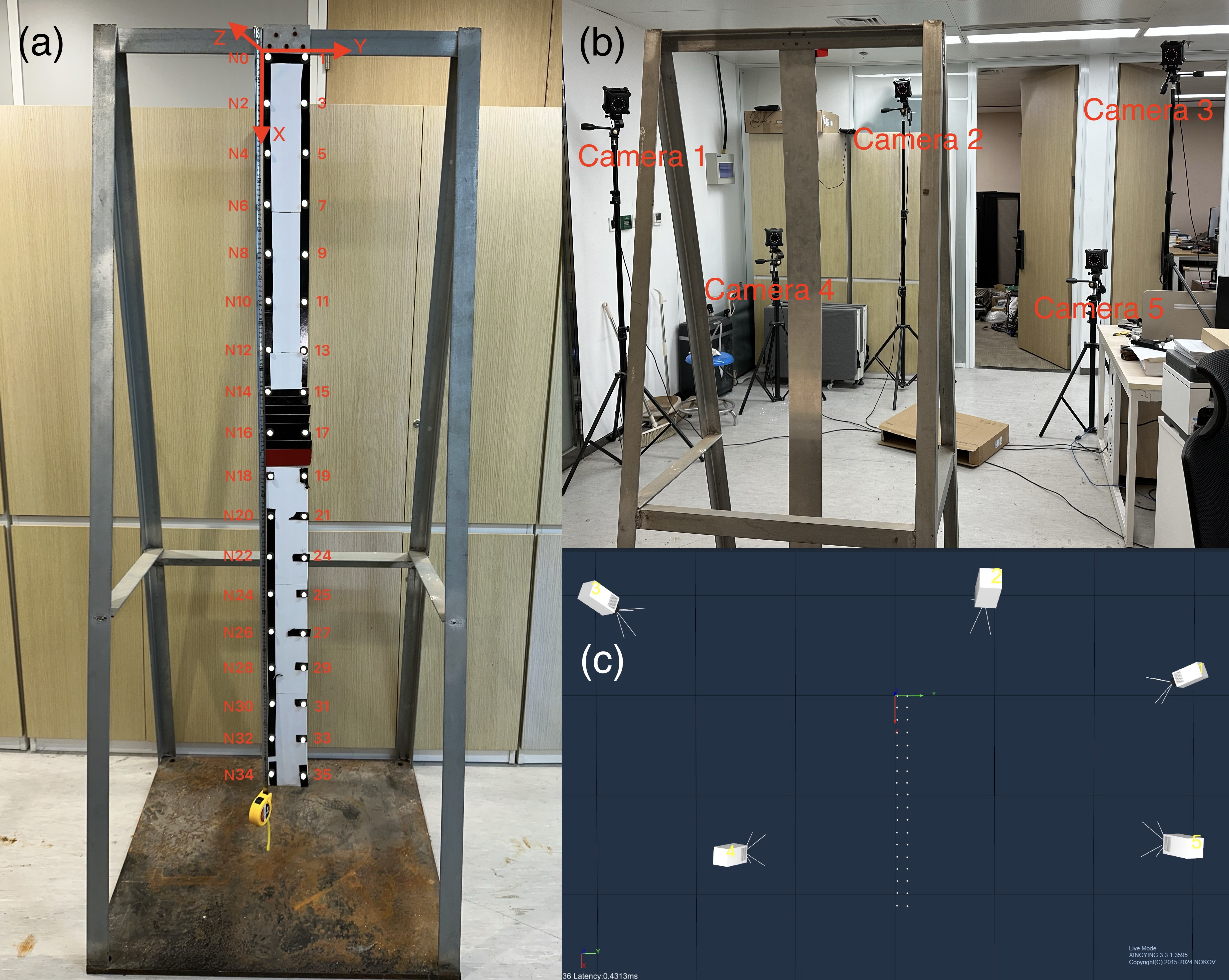}
	\caption{Experimental setup of the cantilever aluminum plate and motion capture system.}
	\label{fig:experimentset}
\end{figure}

To validate the performance of the proposed networks in practical scenarios, a steel support frame was designed to hold a flexible aluminum plate, as illustrated in Fig.~\ref{fig:experimentset}(a). The aluminum plate measures 180 cm in length, 20 cm in width, and 5 mm in thickness. It was configured as a cantilever beam, with one end rigidly fixed. The coordinate system was defined at the fixed end of the plate. Along the length of the plate, 36 reflective markers (indexed from N0 to N35) were evenly spaced at intervals of 20 cm, as indicated in the figure.

A motion capture system was employed to record displacement data from these markers. A total of five cameras were arranged around the experimental setup to capture motion data from different angles, as depicted in Fig.\ref{fig:experimentset}(b). Figure \ref{fig:experimentset}(c) presents a screenshot from the motion capture software, illustrating the relative positions of the experimental plate and the cameras. To minimize reflective interference from the metallic surface, the aluminum plate was covered with white paper and black tape, thereby ensuring high-quality and accurate data acquisition.

\subsection{Data collection}
To excite the physical plate, a knuckle-tapping method was employed, targeting the central region. The tapping locations were randomly chosen within the regions defined by markers N12--N13 and N18--N19, introducing spatial variability. The tap force was uncontrolled, leading to varying excitation magnitudes, while the time intervals between taps ranged randomly from 5 to 15\,s. This variability in location, force, and timing was intentionally introduced to increase the diversity of the dataset for network validation. Since the excitation serves only to generate the structural response and is not required by the current task, the precise numerical values of the taps need not be recorded.

Ten experimental trials were conducted under these randomized excitation conditions to capture the plate's dynamic responses. Each trial lasted 300\,s and was recorded at a sampling rate of 90~Hz, yielding \(90 \, \text{Hz} \times 300 \, \text{s} = 27{,}000\) time steps per sequence. The displacements of 36 reflective markers were measured in both the \(x\)- and \(z\)-directions at each time step.

The resulting dataset consisted of \(10 \, \text{sequences} \times 27{,}000 \, \text{time steps} \times 72 \, \text{dimensions} = 19{,}440{,}000\) data points, which were used for subsequent training and testing of the neural network model. The dataset was divided into training and testing sets following an 8:2 ratio, with 8 trials used for training and the remaining 2 trials for validation and testing.

\subsection{Results}
The experimental setup was consistent with the numerical experiments, employing the same computational platform, network implementation details, and validation procedure. The only difference was that \(L_w\) was set to 1800 (20\,s at 90\,Hz), and the stride was set to 180 (2\,s).

\subsubsection{Reconstruction results}
Seven input channel combinations are considered here, as shown in Table~\ref{tab:model_comparison2}, resulting in seven cases. All input combinations refer only to the displacement in the \(z\)-direction of the nodes marked in Fig.~\ref{fig:experimentset}. For instance, `8,32'   represents that the model inputs are the displacements in the \(z\)-direction of nodes N8 and N32. The model outputs correspond to the \(x\)- and \(z\)-direction displacements of all nodes, except for nodes N0 and N1 (which are fixed on the frame).

\begin{table}[!htbp]
\centering
\caption{Performance comparison of WincaS4, BiLSTM, CNN-BiGRU and Attn-BiLSTM.}
\label{tab:model_comparison2}
\small
\setlength{\tabcolsep}{4pt}
\renewcommand{\arraystretch}{1.06}
\begin{tabular}{ccccccccc}
			\toprule
			\multirow{2}{*}{Model} & \multirow{2}{*}{Metric} & \multicolumn{7}{c}{Input channel combination} \\
			\cmidrule(lr){3-9}
			& & 8,15,24 & 8,24 & 8,32 & 8 & 14 & 20 & 26 \\
			\midrule
			\multirow{4}{*}{WincaS4}
			& MSE   & \textbf{1.21e\textminus{}4} & \textbf{1.30e\textminus{}4} & 1.22e\textminus{}4 & \textbf{1.24e\textminus{}4} & \textbf{1.22e\textminus{}4} & \textbf{1.27e\textminus{}4} & \textbf{1.59e\textminus{}4} \\
			& MAE   & \textbf{7.40e\textminus{}3} & \textbf{7.63e\textminus{}3} & 7.37e\textminus{}3 & \textbf{7.53e\textminus{}3} & \textbf{7.45e\textminus{}3} & \textbf{7.62e\textminus{}3} & \textbf{8.54e\textminus{}3} \\
			& $R^2$(\%) & \textbf{99.07} & \textbf{99.00} & 99.06 & \textbf{99.04} & \textbf{99.07} & \textbf{99.03} & \textbf{98.78} \\
			& rMSE  & \textbf{2.45e\textminus{}4} & \textbf{2.61e\textminus{}4} & 2.47e\textminus{}4 & \textbf{2.51e\textminus{}4} & \textbf{2.45e\textminus{}4} & \textbf{2.56e\textminus{}4} & \textbf{3.20e\textminus{}4} \\
			\midrule
			\multirow{4}{*}{BiLSTM \cite{lu_reconstruction_2023}}
			& MSE   & 1.42e\textminus{}4 & 1.48e\textminus{}4 & 1.62e\textminus{}4 & 1.66e\textminus{}4 & 1.49e\textminus{}4 & 1.59e\textminus{}4 & 2.28e\textminus{}4 \\
			& MAE   & 7.75e\textminus{}3 & 7.92e\textminus{}3 & 8.17e\textminus{}3 & 8.62e\textminus{}3 & 8.07e\textminus{}3 & 8.19e\textminus{}3 & 9.61e\textminus{}3 \\
			& $R^2$(\%) & 98.91 & 98.87 & 98.76 & 98.73 & 98.86 & 98.78 & 98.25 \\
			& rMSE  & 2.87e\textminus{}4 & 2.98e\textminus{}4 & 3.26e\textminus{}4 & 3.34e\textminus{}4 & 3.00e\textminus{}4 & 3.21e\textminus{}4 & 4.60e\textminus{}4 \\
			\midrule
			\multirow{4}{*}{Attn-BiLSTM}
			& MSE   & 1.30e\textminus{}4 & 1.42e\textminus{}4 & \textbf{1.21e\textminus{}4} & 1.50e\textminus{}4 & 1.40e\textminus{}4 & 1.53e\textminus{}4 & 1.94e\textminus{}4 \\
			& MAE   & 7.97e\textminus{}3 & 8.32e\textminus{}3 & \textbf{7.34e\textminus{}3} & 8.00e\textminus{}3 & 7.87e\textminus{}3 & 8.20e\textminus{}3 & 9.09e\textminus{}3 \\
			& $R^2$(\%) & 99.00 & 98.91 & \textbf{99.07} & 98.85 & 98.93 & 98.82 & 98.51 \\
			& rMSE  & 2.62e\textminus{}4 & 2.87e\textminus{}4 & \textbf{2.44e\textminus{}4} & 3.02e\textminus{}4 & 2.81e\textminus{}4 & 3.09e\textminus{}4 & 3.92e\textminus{}4 \\
			\midrule
			\multirow{4}{*}{CNN-BiGRU~\cite{huang_reconstruction_2024}}
			& MSE   & 3.34e\textminus{}3 & 4.38e\textminus{}3 & 4.30e\textminus{}3 & 4.35e\textminus{}3 & 4.42e\textminus{}3 & 4.58e\textminus{}3 & 4.37e\textminus{}3 \\
			& MAE   & 4.14e\textminus{}2 & 4.70e\textminus{}2 & 4.66e\textminus{}2 & 4.61e\textminus{}2 & 4.67e\textminus{}2 & 4.78e\textminus{}2 & 4.62e\textminus{}2 \\
			& $R^2$(\%) & 74.35 & 66.36 & 66.94 & 66.59 & 66.02 & 64.83 & 66.46 \\
			& rMSE  & 6.73e\textminus{}3 & 8.83e\textminus{}3 & 8.68e\textminus{}3 & 8.77e\textminus{}3 & 8.92e\textminus{}3 & 9.23e\textminus{}3 & 8.81e\textminus{}3 \\
			\bottomrule
		\end{tabular}
\end{table}

As shown in Table~\ref{tab:model_comparison2}, WincaS4 outperforms the other models in most input channel combinations. The only exception is the case `8,32', in which Attn-BiLSTM has a slight edge. Overall, WincaS4 achieves the best performance across the tested scenarios.

\begin{figure}[p]
	\centering
	\includegraphics[width=.86\linewidth]{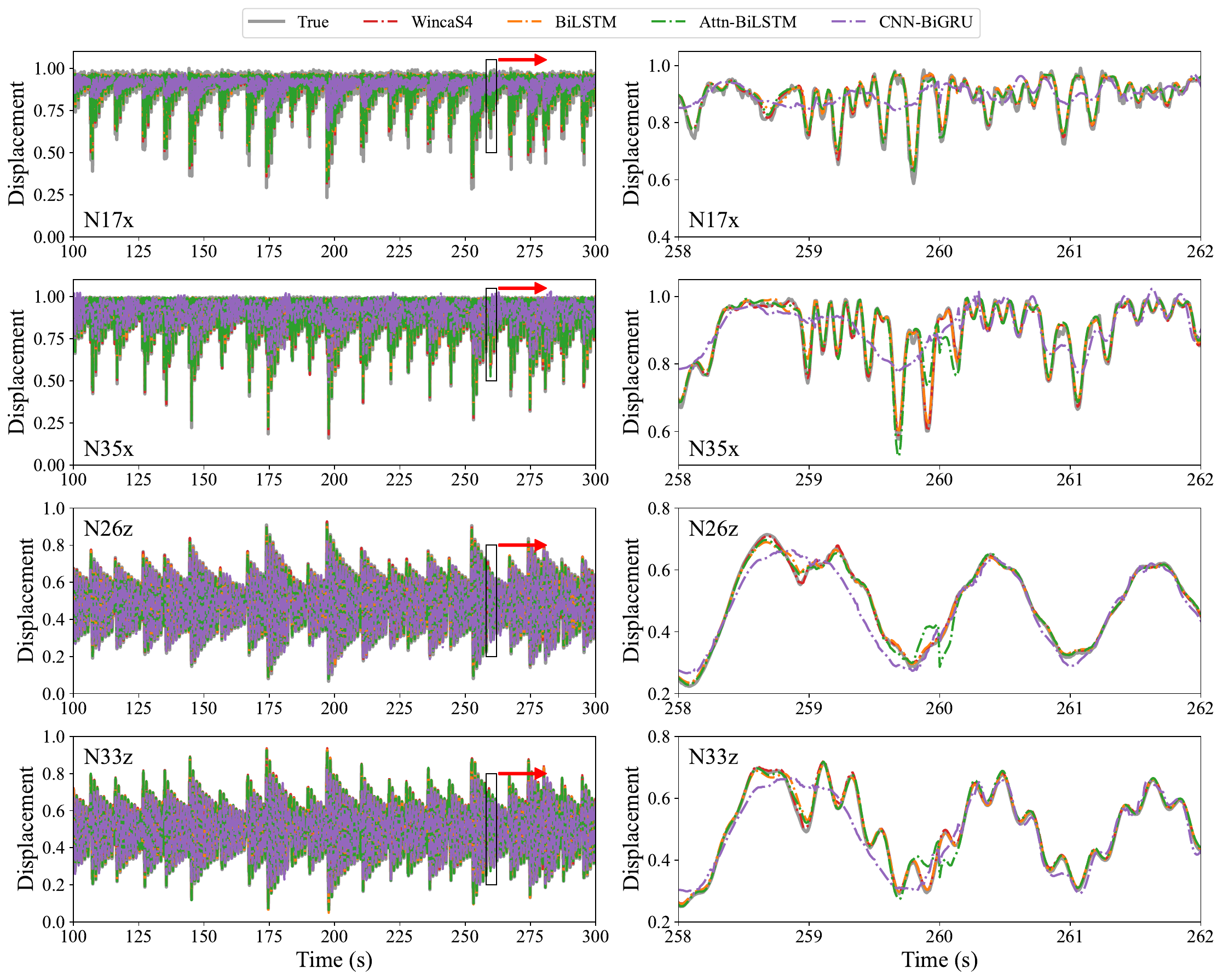}
	\caption{Comparison of reconstructed responses in channels N17x, N35x, N26z, and N33z.}
	\label{fig:ExperimentalComparison1}
\par\vspace{12pt}
\includegraphics[width=.88\linewidth]{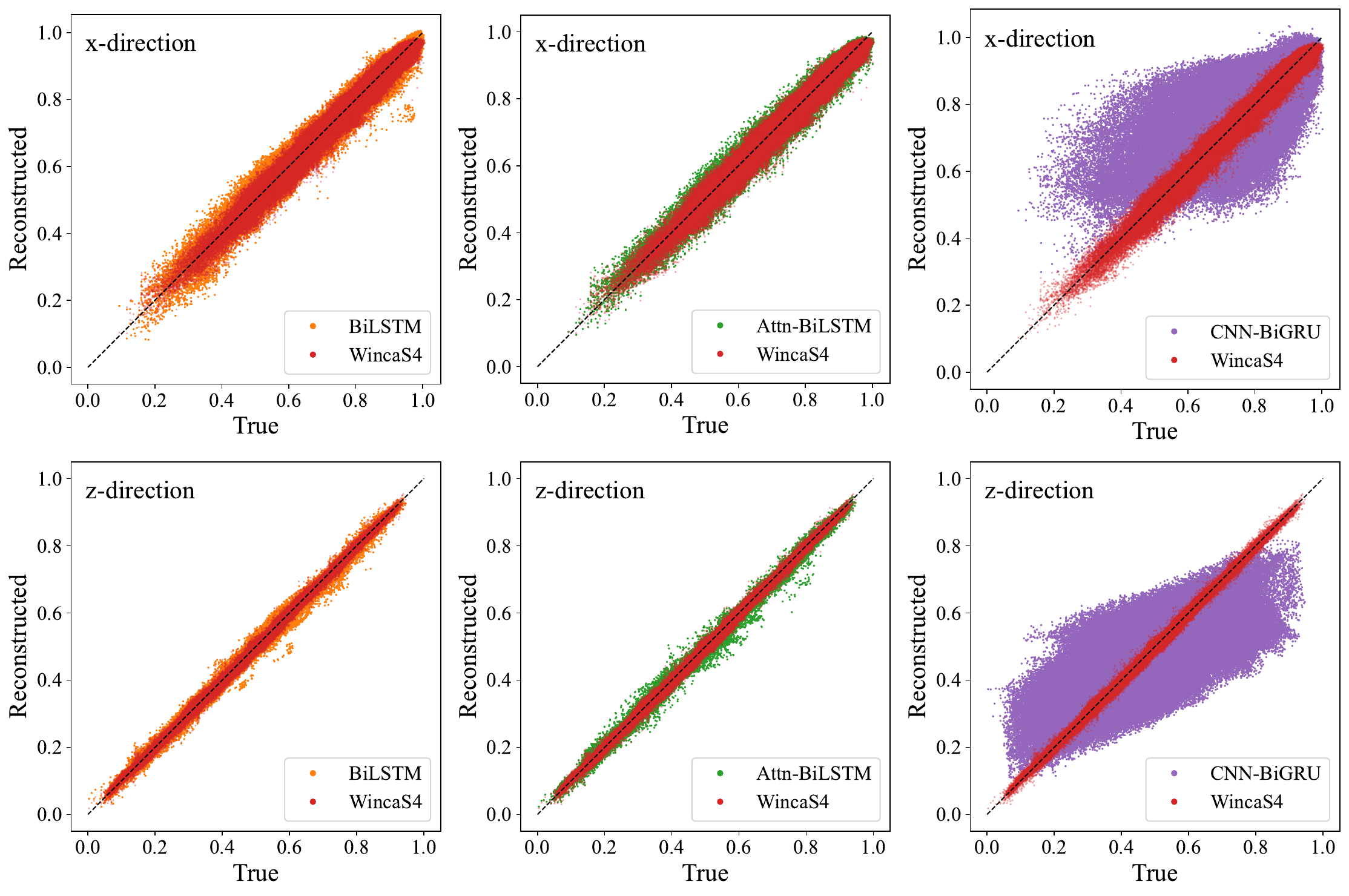}
	\caption{Parity plots comparing WincaS4 with other models in x- and z-direction responses.}
	\label{fig:ExperimentalComparison2}
\end{figure}

Fig.~\ref{fig:ExperimentalComparison1} shows the reconstruction results of Case  `8'   in four channels: N17x, N35x, N26z, and N33z, representing the \(x\)-direction displacements of nodes N17 and N35 and the \(z\)-direction displacements of nodes N26 and N33, respectively.
The first column compares the reconstructed responses of WincaS4, BiLSTM, Attn-BiLSTM, and CNN-BiGRU against the ground truth over the interval 100--300\,s. In this range, the displacement waveforms in the \(x\)- and \(z\)-directions exhibit noticeably different behaviors. The second column zooms into 258--262\,s to highlight local details.
From this closer view, WincaS4 shows near-perfect alignment with the true responses, with almost no visible discrepancy. BiLSTM also performs well, though small deviations---such as those around 259\,s---are observable. Attn-BiLSTM displays more pronounced mismatches, though it maintains moderate accuracy throughout. In contrast, CNN-BiGRU struggles to replicate the true dynamics, resulting in less reliable reconstructions overall.

Fig.~\ref{fig:ExperimentalComparison2} presents parity plots comparing the reconstructed responses of WincaS4 with those of BiLSTM, Attn-BiLSTM, and CNN-BiGRU, respectively. These plots are based on the `8' case across all channels, illustrating how each model's output aligns with the true displacements in both the
\(z\)-  and \(x\)-directions. From the distribution of points relative to the diagonal line, it is evident that WincaS4's reconstructed responses are closer to the ground truth than those of the other models, underscoring WincaS4's superior performance.

\subsubsection{Per-frame latency}
\begin{figure}[!htbp]
	\centering
	\includegraphics[width=1\linewidth]{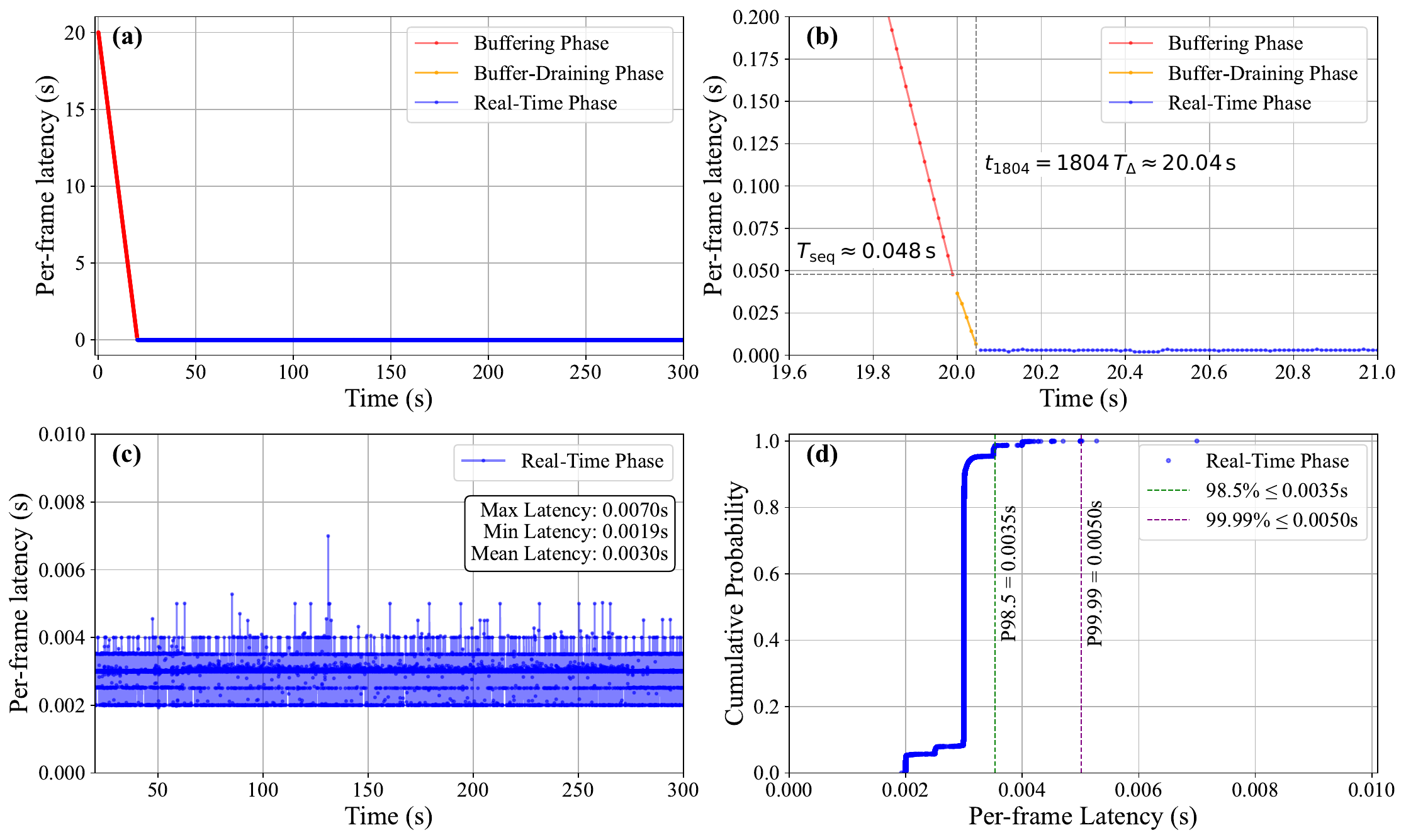}
	\caption{Per-frame latency of WincaS4 inference at a 90~Hz sampling rate;
		(a) per-frame latency throughout WincaS4 inference;
		(b) transition from the buffering phase to the real-time phase;
		(c) per-frame latency in the real-time phase;
		(d) CDF of per-frame latency in the real-time phase.}
	\label{fig:latency_experiment}
\end{figure}

Case~`8,32' in Table~\ref{tab:model_comparison2} was selected to evaluate the per-frame latency of WincaS4 inference. As mentioned before, the cache length of WincaS4 is set to \(L_w = 1800\) (20\,s), which is also the window length used by the baseline models.

In this setting, the average inference latencies of WincaS4 and the baseline models are as follows: 0.0030\,s for WincaS4 in step mode, 0.0389\,s for BiLSTM, 0.0400\,s for Attn-BiLSTM, and 0.0401\,s for CNN-BiGRU. Compared to the smaller window length (\(L_w = 1000\)) used in the numerical example, the inference latencies of the baseline models increase significantly, exceeding the 0.011\,s sampling interval at 90\,Hz and rendering them incapable of real-time reconstruction.
However, due to WincaS4's stepwise processing strategy, the per-frame latency in real-time inference depends only on its step-mode inference latency, which is largely unaffected by the window length \(L_w\).

The per-frame latency during WincaS4 inference is illustrated in Fig.~\ref{fig:latency_experiment}. Panel~(a) shows the latency over a 300-second sequence from Case~`8,32'. Panel~(b) highlights the evolution of latency across the buffering, buffer-draining, and real-time phases. As shown in Eq.~(\ref{eq:latency}), the per-frame latency at the end of the buffering phase equals the sequence-mode inference latency \(T_{\text{seq}}\), as indicated in the figure. The dashed vertical line at approximately 20.04\,s marks the sampling time of the last point shown in orange.

Panel~(c) shows the per-frame latency in the real-time phase, where WincaS4 achieves real-time reconstruction by processing streaming sensor data with an average latency of 0.0030~s, which is only 27\% of the 0.011~s sampling interval. The maximum observed latency is 0.007~s. Panel~(d) presents the CDF of the per-frame latency in the real-time phase. It indicates that 99.99\% of latencies fall below 0.0050~s. This result demonstrates WincaS4's reliable low-latency performance for real-time response reconstruction.

Although the primary experiments in this paper were performed at 50~Hz (Numerical Example) and 90~Hz (Experimental Study), we also measured $t_{\mathrm{seq}}$, $t_{\mathrm{step}}$, and peak memory footprint at higher sampling rates for reference. The complete results are reported in Appendix~C.

In conclusion, the experimental findings validate that WincaS4 successfully fulfills the stringent requirements for real-time response reconstruction as formulated earlier.
By enforcing stepwise processing and maintaining informative historical context through a windowed key--value cache, WincaS4 achieves high reconstruction accuracy while meeting strict real-time requirements across diverse input settings.
It should be noted that the measured inference latency (e.g., 0.0030~s per step) is obtained using the specific hardware and software platform described in this paper, and that only displacement responses were measured using an optical motion capture system, without accelerometer-level noise. These limitations should be considered when interpreting the experimental results.
For future deployment in resource-constrained environments, it is recommended to leverage state-of-the-art inference optimization frameworks (e.g., ONNX Runtime~\cite{onnxruntime}, OpenVINO~\cite{openvino2025}, Apache TVM~\cite{222575}) to further reduce latency and resource consumption.

\FloatBarrier
\section{Conclusion}
In this paper, we present WincaS4, a neural network designed for real-time structural response reconstruction.
By maintaining a windowed key--value cache, WincaS4 confines historical dependency computations to its attention layer, thereby significantly reducing redundant operations when processing streaming data.
Using the stepwise processing approach, the network produces a reconstruction result immediately after each incoming sensor measurement, satisfying the strict timing requirements of real-time applications.
The model is validated on both simulated and experimental datasets, compared with BiLSTM, Attn-BiLSTM, and CNN-BiGRU, and the main conclusions are as follows:

\begin{enumerate}
	\item WincaS4 achieves reliable real-time reconstruction under sampling rates of 50\,Hz and 90\,Hz, with an average inference latency of 0.003\,s that is well below the corresponding sampling intervals and thus satisfies real-time requirements.
By contrast, the inference latencies of all baseline models exceed the sampling intervals, preventing real-time operation.

	\item WincaS4 outperforms the baseline models in most cases, particularly when the number of input channels is limited and the response signals contain indeterminate components, thereby demonstrating robustness across varying conditions.

	\item WincaS4 maintains stable reconstruction accuracy over long sequences; in an 8000\,s test, no accuracy degradation or error accumulation was observed.
\end{enumerate}

Owing to its low latency and stepwise processing ability, WincaS4 shows promise for applications with stringent timing constraints, such as real-time SHM, damage diagnosis, and active control.
When applied in closed-loop control systems, however, the presence of controllers may alter the structural dynamic behavior.
Therefore, the generalization capability of WincaS4 under such conditions remains an open question and warrants further investigation in future studies.

\backsection{CRediT authorship contribution statement}
\textbf{Zian Deng:} Writing -- review \& editing, Writing -- original draft, Visualization, Software, Methodology, Investigation, Formal analysis, Conceptualization.
\textbf{Xiangdong Liu:} Writing -- review \& editing, Supervision.
\textbf{Xiaoyu Lang:} Writing -- review \& editing, Supervision, Conceptualization.
\textbf{Tingxiang Zhang:} Investigation, Data curation.
\textbf{Haikuo Liu:} Validation, Resources.

\backsection{Declaration of competing interest}

The authors declare that they have no known competing financial interests or personal relationships that could have appeared to influence the work reported in this paper.

\backsection{Acknowledgments}
This work has been supported by National Natural Science Foundation of China (Grant No. 62303057, 62203057), and Young Elite Scientists Sponsorship Program by CAST (Grant No. 2023QNRC001).

\backsection{Appendix A. Latency scaling with input dimension and sampling rate}
\renewcommand{\theequation}{A.\arabic{equation}}
\renewcommand{\theHequation}{A.\arabic{equation}}
\setcounter{equation}{0}

This appendix presents analytic results characterizing the dependence of key latency metrics on (i) the number of input channels and (ii) the sampling rate (scaled by a factor~$\alpha>1$).

\backsubsection{A.1. More input channels}
Increasing the number of input channels affects only the initial linear
projection to the fixed \(d_{\text{tc}}\)-dimensional latent space, while all subsequent
network components operate at the same width. Consequently, the sequence- and step-mode latencies increase by small increments
\begin{equation}\label{eq:bound1}
T_{\text{seq}}' = T_{\text{seq}}+\Delta T_{\text{seq}},\qquad
T_{\text{step}}' = T_{\text{step}}+\Delta T_{\text{step}},\qquad
\Delta T_{\text{seq}},\Delta T_{\text{step}}\ll T_{\text{seq}},T_{\text{step}}.
\end{equation}

Provided \(T_{\text{step}}'<T_\Delta\), the new buffer-draining length becomes
\begin{equation}\label{eq:bound2}
N_{\mathrm{bd}}' =
\left\lceil\frac{[T_{\text{seq}}+\Delta T_{\text{seq}}-T_\Delta]_+}
{T_\Delta-(T_{\text{step}}+\Delta T_{\text{step}})}\right\rceil .
\end{equation}

For small increments, the phase boundaries remain unchanged unless the rounded count in Eq.~\eqref{eq:bound2} changes.

\backsubsection{A.2. Higher sampling rate}
Under the practical assumption that the window duration is held constant, increasing the sampling rate by a factor of \(\alpha > 1\) (i.e., $T_\Delta' = T_\Delta/\alpha$) results in a proportionally larger window length, $L_w' = \alpha L_w$. This change affects the inference latency of $T_\text{seq}$ and $T_\text{step}$ to different extents.

The Window Cached Attention and S4 layers dominate the overall computational complexity of WincaS4.
In sequence mode, the complexity of the Window Cached Attention layer is $\mathcal{O}(L_w'^2)$, as each token attends to all tokens within the enlarged window ($L_w' = \alpha L_w$). For the S4 layer, the complexity is $\mathcal{O}(L_w' \log L_w')$ due to the use of FFT-based convolution~\cite{gu_efficiently_2022}.
In step mode, only the dot-product attention between the current query and the cached keys/values scales with the window length, resulting in a linear increase in computational cost (for attention only).

Actual runtime latency also depends on memory access patterns and parallelism.
On our hardware platform, experimental results show that \(T_{\text{seq}}\) exhibits an overall sublinear growth trend with the sampling rate, while \(T_{\text{step}}\) fluctuates slightly around 3~ms (Table~\ref{tab:memory}).
For simplicity, we treat \(T_{\text{step}}\) as constant.

For \(T_{\text{seq}}'<\alpha T_{\text{seq}}\) and \(T_\Delta'>T_{\text{step}}\), Eq.~\eqref{eq:drain} and \(\lceil x\rceil<x+1\) give the conservative upper bound
\begin{equation}\label{eq:bound3}
N_{\mathrm{bd}}'(\alpha)
=\left\lceil\frac{[T_{\text{seq}}'-T_\Delta']_+}{T_\Delta'-T_{\text{step}}}\right\rceil
<\frac{T_{\text{seq}}'}{T_\Delta'-T_{\text{step}}}
<\frac{\alpha^{2}\,T_{\text{seq}}}{T_\Delta-\alpha\,T_{\text{step}}}.
\end{equation}

The requirement \(T_{\text{step}}<T_\Delta'\) imposes an upper limit on the scaling factor
\begin{equation}\label{eq:bound4}
1 < \alpha < \alpha_{\max} = \frac{T_\Delta}{T_{\text{step}}}\;.
\end{equation}

As \(\alpha\) approaches \(\alpha_{\max}\) from below, the upper bound in Eq.~\eqref{eq:bound3} diverges rapidly,
\begin{equation}\label{eq:bound5}
\frac{\alpha^{2}\,T_{\text{seq}}}{T_\Delta-\alpha\,T_{\text{step}}}
\;\sim\;
\frac{\alpha_{\max}^{2}\,T_{\text{seq}}}{T_\Delta}
\frac{1}{1-\alpha/\alpha_{\max}}
\;\longrightarrow\;\infty .
\end{equation}
If \(T_{\text{seq}}'\) stays above \(T_{\text{step}}\) by a positive margin, \(N_{\mathrm{bd}}'(\alpha)\) also diverges as \(\alpha\) approaches \(\alpha_{\max}\).

For practical sampling rate scaling, e.g., \(1 < \alpha \le 0.9\,\alpha_{\max}\), the denominator in Eq.~\eqref{eq:bound3} satisfies \(T_\Delta - \alpha T_{\text{step}} \ge 0.1 T_\Delta\). Under this condition, the buffer-draining length satisfies
\begin{equation}\label{eq:bound6}
N_{\mathrm{bd}}'(\alpha)
\;<\;
10\,\alpha^{2}\,\frac{T_{\text{seq}}}{T_\Delta}\,.
\end{equation}

The duration of the buffer-draining phase is therefore \(N_{\mathrm{bd}}'(\alpha)\,T_\Delta'<10\,\alpha\,T_{\mathrm{seq}}\).

\backsection{Appendix B. Supplementary comparison with streaming LSTM}
\renewcommand{\thetable}{B.\arabic{table}}
\renewcommand{\theHtable}{B.\arabic{table}}
\setcounter{table}{0}

Although WincaS4 is not designed to compete with simple RNNs such as streaming LSTM in terms of inference speed, a direct comparison can provide valuable insight into the trade-offs between accuracy and latency under different conditions. For this purpose, we replaced the bidirectional structure in the BiLSTM \cite{lu_reconstruction_2023} of the baseline model with a unidirectional LSTM containing 512 neurons, thereby restoring the recurrent property and ensuring that the total parameter count remains comparable. Hereafter, we refer to this modified network as LSTM (streaming). The training and evaluation procedures, as well as the hardware platform and software environment, were kept exactly the same as for the other baseline models. The only difference is that during inference, LSTM (streaming) processes the entire sequence in a causal, step-by-step manner, and achieves an average per-frame inference latency of 0.127~ms.

\begin{table}[H]
\centering
\caption{Performance comparison of WincaS4 and LSTM (streaming).}
\label{tab:performance}
\footnotesize
\setlength{\tabcolsep}{3.1pt}
\renewcommand{\arraystretch}{1.05}
\begin{tabular*}{\linewidth}{@{\extracolsep{\fill}}ccccccccccc@{}}
			\toprule
			\multirow{2}{*}{Case} & \multirow{2}{*}{$\alpha$} & \multirow{2}{*}{$N_i$}
			& \multicolumn{4}{c}{WincaS4}
			& \multicolumn{4}{c}{LSTM (streaming)} \\
			\cmidrule(lr){4-7}\cmidrule(lr){8-11}
			& & & MSE & MAE & $R^2$(\%) & rMSE
			& MSE & MAE & $R^2$(\%) & rMSE \\
			\midrule
			1  & 0   & 3
			& 2.91e\textminus{}5 & 3.83e\textminus{}3 & \textbf{99.82} & 1.05e\textminus{}4
			& \textbf{2.70e\textminus{}5} & \textbf{2.05e\textminus{}3} & 99.76     & \textbf{1.01e\textminus{}4} \\
			2  & 0   & 2
			& 6.74e\textminus{}5 & 5.52e\textminus{}3 & 99.53     & 2.46e\textminus{}4
			& \textbf{5.16e\textminus{}5} & \textbf{2.82e\textminus{}3} & \textbf{99.55} & \textbf{1.92e\textminus{}4} \\
			3  & 0   & 1
			& \textbf{1.43e\textminus{}4} & 7.54e\textminus{}3 & \textbf{99.15} & \textbf{5.17e\textminus{}4}
			& 1.64e\textminus{}4          & \textbf{6.09e\textminus{}3} & 98.56     & 6.10e\textminus{}4        \\
			4  & 0.3 & 3
			& \textbf{1.91e\textminus{}5} & \textbf{3.32e\textminus{}3} & \textbf{99.90} & \textbf{7.30e\textminus{}5}
			& 1.10e\textminus{}4          & 6.89e\textminus{}3          & 99.37     & 4.27e\textminus{}4        \\
			5  & 0.3 & 2
			& \textbf{1.74e\textminus{}5} & \textbf{3.20e\textminus{}3} & \textbf{99.91} & \textbf{6.61e\textminus{}5}
			& 1.27e\textminus{}4          & 7.26e\textminus{}3          & 99.27     & 4.94e\textminus{}4        \\
			6  & 0.3 & 1
			& \textbf{1.20e\textminus{}4} & \textbf{8.25e\textminus{}3} & \textbf{99.37} & \textbf{4.56e\textminus{}4}
			& 6.70e\textminus{}4          & 1.93e\textminus{}2          & 96.13     & 2.61e\textminus{}3        \\
			7  & 0.6 & 3
			& \textbf{1.26e\textminus{}5} & \textbf{2.87e\textminus{}3} & \textbf{99.93} & \textbf{4.82e\textminus{}5}
			& 1.03e\textminus{}4          & 6.63e\textminus{}3          & 99.41     & 4.02e\textminus{}4        \\
			8  & 0.6 & 2
			& \textbf{2.97e\textminus{}5} & \textbf{4.00e\textminus{}3} & \textbf{99.84} & \textbf{1.13e\textminus{}4}
			& 1.35e\textminus{}4          & 7.27e\textminus{}3          & 99.23     & 5.26e\textminus{}4        \\
			9  & 0.6 & 1
			& \textbf{1.46e\textminus{}4} & \textbf{9.35e\textminus{}3} & \textbf{99.24} & \textbf{5.55e\textminus{}4}
			& 6.08e\textminus{}4          & 1.83e\textminus{}2          & 96.51     & 2.37e\textminus{}3        \\
			10 & 0.0 & 2
			& \textbf{4.93e\textminus{}5} & 4.62e\textminus{}3          & \textbf{99.65} & \textbf{1.80e\textminus{}4}
			& 5.12e\textminus{}5          & \textbf{3.10e\textminus{}3} & 99.55     & 1.91e\textminus{}4        \\
			11 & 0.3 & 2
			& \textbf{4.04e\textminus{}5} & \textbf{5.07e\textminus{}3} & \textbf{99.79} & \textbf{1.54e\textminus{}4}
			& 1.26e\textminus{}4          & 7.30e\textminus{}3          & 99.27     & 4.90e\textminus{}4        \\
			12 & 0.6 & 2
			& \textbf{4.70e\textminus{}5} & \textbf{5.87e\textminus{}3} & \textbf{99.75} & \textbf{1.79e\textminus{}4}
			& 1.22e\textminus{}4          & 7.04e\textminus{}3          & 99.30     & 4.76e\textminus{}4        \\
			13 & 0.9 & 2
			& \textbf{2.83e\textminus{}5} & \textbf{3.71e\textminus{}3} & \textbf{99.85} & \textbf{1.08e\textminus{}4}
			& 1.25e\textminus{}4          & 7.22e\textminus{}3          & 99.29     & 4.88e\textminus{}4        \\
			14 & 1.2 & 2
			& \textbf{5.53e\textminus{}5} & \textbf{5.69e\textminus{}3} & \textbf{99.70} & \textbf{2.11e\textminus{}4}
			& 1.28e\textminus{}4          & 7.08e\textminus{}3          & 99.27     & 4.99e\textminus{}4        \\
			\bottomrule
		\end{tabular*}
\end{table}

As shown in Table~\ref{tab:performance}, the LSTM (streaming) network achieves competitive results in the simplest cases (Cases 1--3), which involve fully deterministic excitations without any added random signals or unpredictable disturbances. Such ideal conditions are rarely encountered in real-world SHM scenarios. Once the excitation becomes more complex and unpredictable, or the number of input channels decreases, the performance of streaming LSTM degrades rapidly (e.g., see Cases 6 and 9), and its reconstruction accuracy is of no practical significance for engineering applications.

In summary, for challenging SHM tasks, WincaS4 consistently delivers high reconstruction accuracy and robustness, even under sparse input and noisy excitations. Nonetheless, if the environment and response signals are simple, or if only rough estimates are required, streaming LSTM and similar simple RNN-based approaches remain a viable option due to their extremely low inference latency.

\backsection{Appendix C. Latency and memory footprint across sampling rates}
\renewcommand{\thetable}{C.\arabic{table}}
\renewcommand{\theHtable}{C.\arabic{table}}
\setcounter{table}{0}

To supplement the main experimental results, we report the inference latency and GPU memory usage of the network at a range of higher sampling rates (corresponding to larger $L_w$ values) in Table~\ref{tab:memory}. Specifically, we record $t_{\mathrm{seq}}$ (sequence-mode latency), $t_{\mathrm{step}}$ (step-mode latency), $M_{\mathrm{seq}}$ (peak GPU memory usage during sequence mode), and $M_{\mathrm{step}}$ (peak GPU memory usage during step mode).
Except for 50~Hz and 90~Hz, the results in this table were obtained by increasing $L_w$ to simulate higher sampling rates, without retraining or new data. This has no impact on the reported inference latency and memory usage, which depend on $L_w$ rather than the trained weights or data values.

\begin{table}[!htbp]
\centering
\caption{Inference latency and memory usage at different sampling rates.}
\label{tab:memory}
\small
\setlength{\tabcolsep}{7pt}
\renewcommand{\arraystretch}{1.07}
\begin{tabular}{cccccc}
		\toprule
Hz & $L_w$ & $t_{\mathrm{seq}}$ (s) & $t_{\mathrm{step}}$ (s) & $M_{\mathrm{seq}}$ (MB) & $M_{\mathrm{step}}$ (MB)  \\
		\midrule
		50  & 1000 & 0.021182 & 0.003003 &  944.4 &  89.6 \\
		90  & 1800 & 0.047666 & 0.002968 & 1864.4 &  90.0 \\
		120 & 2400 & 0.056731 & 0.003033 & 3702.3 &  92.1 \\
		150 & 3000 & 0.060097 & 0.003024 & 3704.5 &  91.6 \\
		200 & 4000 & 0.088642 & 0.003043 & 3707.6 &  92.8 \\
		240 & 4800 & 0.073482 & 0.003032 & 7380.2 &  93.8 \\
		300 & 6000 & 0.076457 & 0.003023 & 7384.5 &  95.0 \\
		\bottomrule
	\end{tabular}
\end{table}

Notably, the staircase pattern in $M_{\mathrm{seq}}$ as $L_w$ increases is likely caused by the FFT-based convolution in the S4 layer, where the CUDA backend (cuFFT) allocates workspace in large blocks, resulting in memory usage increasing only at certain sequence length thresholds.

\backsection{Data availability}
Data will be made available on request.

\end{document}